\documentclass[11pt,a4paper]{article}
\usepackage[T1]{fontenc}
\usepackage[utf8]{inputenc}
\usepackage{lmodern}
\usepackage[margin=2.5cm]{geometry}
\usepackage{amsmath,amssymb}
\usepackage{graphicx}
\usepackage{booktabs,multirow}
\usepackage{float}
\usepackage[font=small,labelfont=bf,labelsep=period]{caption}
\usepackage[numbers,sort&compress]{natbib}
\usepackage{authblk}
\usepackage{microtype}
\usepackage{xcolor}
\usepackage[colorlinks=true,linkcolor=blue!60!black,citecolor=blue!60!black,urlcolor=blue!60!black]{hyperref}
\graphicspath{{figures/}}

\title{Multi-View Representation Learning for Regional Opportunity Spaces and Industrial Path Development}
\author[1,2,*]{Philipp Stark}
\author[3]{Alexandros Sopasakis}
\author[1]{Ola Hall}
\author[1,2]{Markus Grillitsch}
\affil[1]{Department of Human Geography, Lund University, 221 00 Lund, Sweden}
\affil[2]{CIRCLE (Centre for Innovation Research), Lund University, 221 00 Lund, Sweden}
\affil[3]{Centre for Mathematical Sciences, Lund University, 221 00 Lund, Sweden}
\affil[*]{Corresponding author: \href{mailto:philipp.stark@keg.lu.se}{philipp.stark@keg.lu.se}}
\date{December 2026}

\begin{document}
\maketitle

\begin{abstract}
Regional opportunities for industrial development arise when local conditions favor particular economic activities. These conditions depend in part on a region's existing industry profile and on the economic relationships among its activities. Heterogeneous data sources on mobility, production, and firm ownership provide complementary evidence about this underlying industrial structure. We therefore develop a multi-view representation-learning framework for industries that integrates these different sources into a shared latent representation. By using graph diffusion, the framework captures both direct and indirect connections between industries. Applied to Swedish industries over three decades and three classification versions, the learned representation places industries from different classification periods within a common latent space. To evaluate this operationalization of opportunity, we construct an opportunity-density measure by combining latent similarity with local industry size. Higher opportunity density is consistently associated with industry entry and startup formation and with lower industry exit. Across classification periods, a one-standard-deviation increase in opportunity density is associated with 5.3--6.2 percentage-point higher industry-entry probabilities (117--136\% of baseline rates), 8.9--13.7 percentage-point lower industry-exit probabilities (145--208\%), and 1.1--1.7 percentage-point higher startup-formation probabilities (131--187\%). Opportunity density remains associated with these outcomes in 41 of 42 models after accounting for information contained in the individual data sources. Our machine-learning framework shows how heterogeneous data can be integrated into a common latent structure and used to operationalize regional opportunity spaces, providing a new approach to studying industrial path development.
\end{abstract}


\begin{quote}
\small\textbf{Significance statement.} Environmental pressures, geopolitical tensions, and technological disruption fundamentally change the conditions for industrial development and sustained wellbeing. Understanding industrial transformation is difficult because it depends on complex interactions between industries through multiple types of relations. These form opportunity spaces that vary between places and over time. We develop a methodology that trains machine-learning models on heterogeneous data sources to capture these interrelations and represent evolving regional opportunity spaces for industrial transformation. Using Sweden’s rich, linkable longitudinal data as a testbed, we show that regional opportunity spaces are strong predictors of industrial change over three decades. The methodology works with different data sources and scales, holding strong promise for studying opportunities and limitations for industrial transformation worldwide.
\end{quote}

\section{Introduction}
Regional opportunities for industrial development arise when regional conditions favor some economic activities over others. The concept of a regional opportunity space captures these conditions that make some activities more favourable than others at a given time. They depend on the capabilities and constraints present in a region, but also on actors that recognize, pursue, and reshape them. Opportunity spaces therefore vary across regions, over time, and between actors, and include both conditions that enable development and constraints that may prevent it. Understanding regional development consequently requires understanding the opportunity space within which new economic activities can emerge~\cite{grillitschTrinityChangeAgency2020,kurikkaRegionalOpportunitySpaces2023,grillitschPatternsOpportunitySpaces2025,boschmaRelatednessDriverRegional2017}.

However, regional opportunity spaces are latent constructs and cannot be observed directly. Their different components must instead be inferred from observable evidence about regional conditions~\cite{hidalgoBuildingBlocksEconomic2009}. One important component is the industrial structure of a region: the industries present, the relations among them, and the economic structures through which they are connected. Heterogeneous data sources provide partial evidence about this industrial-structural component, but no single source captures it in its entirety~\cite{neffkeSkillRelatednessFirm2013,diodatoWhyIndustriesCoagglomerate2018,hobergTextBasedNetworkIndustries2016}.

Moreover, these sources provide different views on the same phenomena. They may share common patterns while also capturing distinct and complementary relations between industries~\cite{diodatoWhyIndustriesCoagglomerate2018,liEvaluatingPrincipleRelatedness2024,kivelaMultilayerNetworks2014}. Representing the industrial-structural component of regional opportunity spaces therefore requires an approach that can integrate heterogeneous relational evidence while retaining the information contained in its different sources.

Several research traditions infer regional development from observable economic structure.
The principle of relatedness shows that regions are more likely to develop activities related
to those already present~\cite{hidalgoPrincipleRelatedness2018,hidalgoEconomicComplexityTheory2021},
while research on industrial branching links such development to capabilities associated with
existing activities~\cite{boschmaRelatednessDriverRegional2017,neffkeHowRegionsDiversify2011}.
Product-space and economic-complexity approaches similarly infer development possibilities
and underlying productive capacities from observed activity structures
~\cite{hidalgoProductSpaceConditions2007,hidalgoBuildingBlocksEconomic2009,
ballandSmartSpecializationPolicy2019}.

\begin{figure}[t]
    \centering
    \includegraphics[width=\textwidth]
    {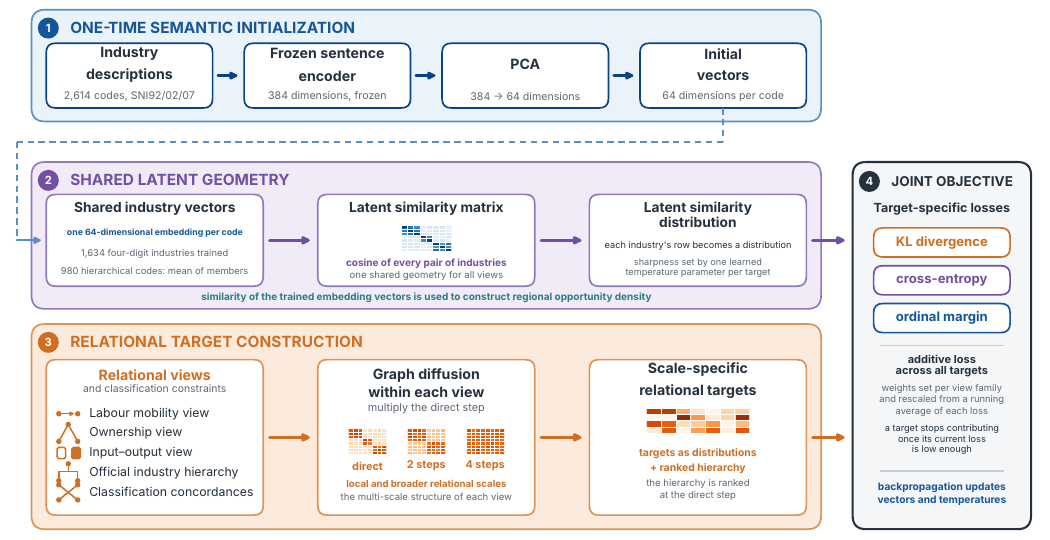}
    \caption{\textbf{Overview of multi-view representation learning.}
    Official industry descriptions are encoded as 384-dimensional sentence
    embeddings and reduced by principal component analysis to initialize
    64-dimensional latent industry vectors; text is used only for
    initialization. Labour mobility, common ownership, input--output relations,
    the industry hierarchy, and classification concordances are converted into
    fixed training targets at one or more diffusion scales, with a direct
    ordinal target for the hierarchy. The shared latent vectors define one
    cosine-similarity geometry. For each categorical target,
    temperature-scaled cosine scores are converted to a predicted row
    distribution and compared with the empirical target using
    Kullback--Leibler divergence or cross-entropy; the direct hierarchy target
    uses an ordinal margin loss. The weighted losses jointly update the latent
    vectors and target temperatures. The normalized learned vectors define the
    latent similarity matrix used in subsequent analyses.}
    \label{fig:model-architecture}
\end{figure}

Yet regional development is not restricted to a single form of relatedness. Different economic relations can reveal different aspects of industrial structure: worker movements provide evidence about shared skill requirements~\cite{neffkeSkillRelatednessFirm2013}, while production linkages and co-agglomeration patterns capture dependencies and complementarities between industries~\cite{diodatoWhyIndustriesCoagglomerate2018,delgadoClustersConvergenceEconomic2014}. Industries combined within the same enterprise provide another form of relational evidence, reflecting organizationally feasible combinations of activities and potentially shared resources and economies of scope~\cite{teeceEconomiesScopeScope1980,bryceGeneralInterindustryRelatedness2009}. Similarity in the activities performed by industries, as encoded in official industry descriptions, provides yet another perspective on how industries are connected~\cite{hobergTextBasedNetworkIndustries2016}. Development can also involve combinations beyond established patterns of relatedness~\cite{frenkenRelatedVarietyUnrelated2007,grillitschUnrelatedKnowledgeCombinations2018}.

What is missing is a way to represent these heterogeneous relational structures jointly, preserving their information richness while balancing shared and complementary information. To address this, we develop a self-supervised multi-view representation-learning framework, building on graph and multi-view representation learning~\cite{hamiltonRepresentationLearningGraphs2017,parkRelationalKnowledgeDistillation2019,dongMetapath2vecScalableRepresentation2017,shiMvn2vecPreservationCollaboration2018,schlichtkrullModelingRelationalData2018}. The framework represents different relational sources as distinct graphs over the same set of industry nodes. The sources are labour mobility (worker flows between industries), common ownership (co-occurrence of industries within enterprises), and input–output relations (production linkages). Additionally, industry descriptions (labels describing the industry) provide an initial representation of similarity between industrial activities and are encoded once using a small pretrained sentence encoder. Building on this initialization, each relational source captures a different aspect of the economic structure connecting industries, and we use these signals to train the embedding. Because relevant connections may extend beyond directly linked industry pairs, graph diffusion is used to capture both direct and indirect relational structure within each source~\cite{coifmanDiffusionMaps2006,gasteigerDiffusionImprovesGraph2019,bertagnolliDiffusionGeometryMultiplex2021,zhangGraphDiffusionEnhanced2026}. This means that indirect (second-, third-order, etc.) relations of an industry are also mined from the graphs and learned. Together with industry hierarchy and classification concordance constraints, these sources jointly shape a shared latent representation in which each industry is represented by a 64-dimensional embedding vector. Similarity between these vectors defines latent proximity between industries and provides the basis for the regional evaluation that follows (Fig.~\ref{fig:model-architecture}).

To operationalise regional opportunity spaces, we combine cosine similarity in the latent industry representation with local industry size (number of employees) to construct an opportunity-density measure. Opportunity density captures how closely a focal industry relates to a region's existing industry portfolio, with industries weighted by their local employment. Higher opportunity density therefore means that the region's employment-weighted industry portfolio is, on average, more closely related to the focal industry. We interpret such a configuration as indicating that the existing industrial structure provides a combination of conditions that is favourable to the development of activities in the focal industry. Opportunity density is thus used to evaluate regional opportunity spaces for industrial path development.

We apply the framework to Swedish industries over three decades, spanning three successive versions of the Swedish Standard Industrial Classification (SNI92, SNI02, and SNI07), Sweden's implementation of NACE~\cite{statisticsswedenscbMIS200722007,europeancommissionNACERev22008}. We evaluate whether the learned representation reconstructs the underlying relational sources, preserves meaningful industry structure, and links industries across successive classification systems. For the regional evaluation, we examine whether opportunity density is associated with subsequent industry entry, industry exit, and startup formation, and whether these associations remain when densities derived from the individual relational sources are included in the same models.

\section{Results}
\label{sec:results}
We first examine how the relational sources differ and how well the shared latent representation captures their relationships. We then assess its classification structure and cross-version correspondence. Finally, we perform the regional evaluation based on the opportunity density measure. We assess whether the associations between opportunity density and regional outcomes persist in held-out municipalities (five-fold spatial cross-fitting) and held-out subsequent years. We also assess their stability across representations trained from perturbed initializations. Finally, we test whether opportunity density carries information beyond the individual relational sources.

\subsection{Complementarity of relational sources}
\label{sec:results-complementarity}

\begin{figure}[t]
    \centering
    \includegraphics[width=\textwidth]
    {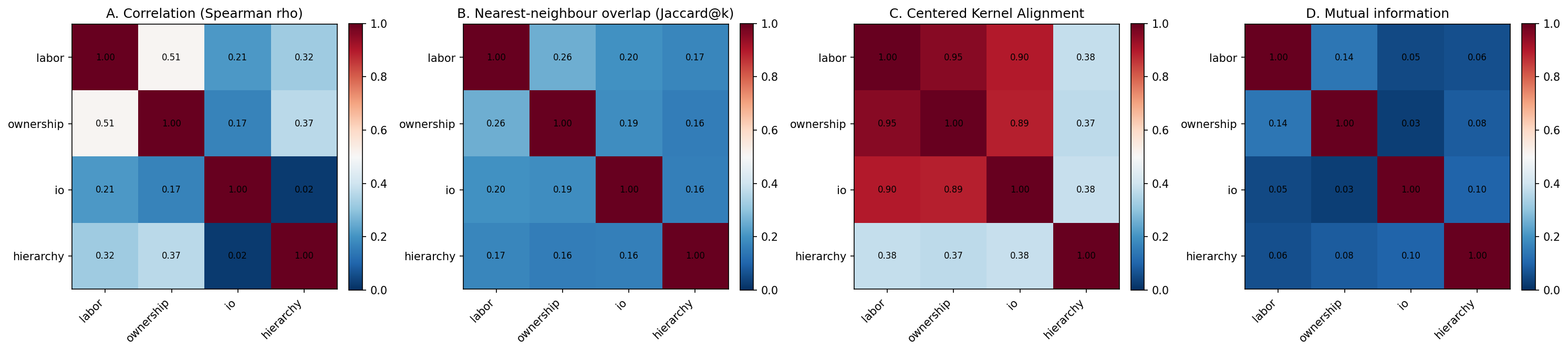}
    \caption{\textbf{Complementarity of relational sources.}
    All comparisons are calculated at the SNI07 two-digit division level.
    Labels labor, ownership, io, and hierarchy denote labour mobility,
    common ownership, input--output relations, and industry hierarchy.
    Panel A reports pairwise Spearman rank correlations; Panel B reports the
    mean Jaccard overlap between each source's ten nearest neighbours;
    Panel C reports centered kernel alignment; and Panel D reports symmetric
    $k$-nearest-neighbour mutual information. The figure is restricted to the
    relational sources included in the reported representation. Diagonal
    values are mechanical; mutual-information diagonal entries are fixed at one rather than estimated self-information.}
    \label{fig:source-complementarity}
\end{figure}

The relational sources capture different aspects of industrial relatedness (Fig.~\ref{fig:source-complementarity}). At the common level of SNI07 two-digit divisions, pairwise rank correlations range from $0.02$ between input--output relations and the industry hierarchy to $0.51$ between labour mobility and common ownership. The sources also differ in their local neighbourhoods: across all pairs of sources, the mean Jaccard overlap among their ten nearest neighbours is only $0.16$--$0.26$. Mutual information, which also captures nonlinear dependence, ranges from $0.03$ to $0.14$.

At the broader matrix level, centered kernel alignment is higher among labour mobility, common ownership, and input--output relations ($0.89$--$0.95$). Missing pairs are zero-filled for this calculation, so shared sparsity can contribute to the high alignment. The sources therefore combine some broad structural agreement with substantial differences in which industries they connect most closely, motivating their joint use.

\subsection{Reconstructing heterogeneous evidence in one geometry}
\label{sec:results-reconstruction}

The shared latent representation more closely matches the economic relations than the original sentence encoder does (Table~\ref{tab:rho-table}). Mean Spearman correlations rise from $0.422$ to $0.595$ for labour mobility and from $0.449$ to $0.712$ for common ownership. For input--output relations, the correlation reaches $0.911$ at the two-digit level, compared with $0.180$ for the sentence encoder; averaging four-digit cosine similarities to division pairs gives $0.665$, compared with $0.219$.

This comparison uses the original 384-dimensional sentence encoder, before its reduction to the 64-dimensional semantic initialization. It therefore compares two complete representations, rather than isolating training at a fixed dimension. Greater alignment with economic relations comes with lower alignment with the industry hierarchy: the Spearman correlation between cosine distance and classification-tree distance, computed on pairs balanced across the four hierarchy tiers, falls from $0.678$ to $0.372$ (Materials and Methods). The shared latent geometry thus accommodates several economic relationships while retaining a weaker correspondence with the classification tree. Period-specific reconstruction correlations and evaluation Kullback--Leibler (KL) divergence are reported in the Supporting Information, Table~\ref{si:tab:source-period-metrics}.

\begin{table}[t]
\centering
\begin{tabular}{lrrr}
\toprule
Relational source & Sentence encoder & Joint & $\Delta$ \\
\midrule
Labour mobility & 0.4221 & 0.5946 & 0.1726 \\
Common ownership & 0.4491 & 0.7115 & 0.2624 \\
Input--output (2-digit) & 0.1804 & 0.9110 & 0.7306 \\
Input--output (4-digit) & 0.2191 & 0.6652 & 0.4461 \\
Industry hierarchy & 0.6779 & 0.3721 & -0.3058 \\
\bottomrule
\end{tabular}

\caption{Reconstruction of relational sources: original sentence encoder (384 dimensions) versus joint representation (64 dimensions). Labour mobility and common ownership report mean Spearman correlations across classification periods. Input--output correlations use SNI07 two-digit hub cosines or four-digit cosines averaged to division pairs. Industry hierarchy compares cosine distance with tree distance on pairs balanced across hierarchy tiers: all same-group and same-division pairs, plus 5,000 sampled pairs from each of the same-section and different-section tiers. $\Delta$ is joint minus sentence encoder.}
\label{tab:rho-table}
\end{table}

\subsection{Structure of the shared latent representation}
\label{sec:results-emergent}

\subsubsection{Hierarchy preservation}

\begin{figure}[t]
    \centering
    \includegraphics[width=0.6\textwidth]{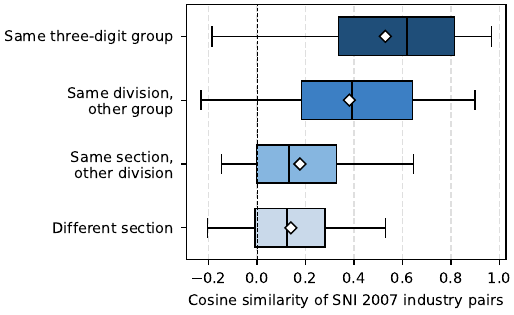}
    \caption{\textbf{Preservation of the official industry hierarchy.}
    Cosine similarity between all 188,805 pairs of SNI07 four-digit industries in the learned representation, by the closest shared level of the classification. Boxes show quartiles, vertical lines medians, diamonds means, and whiskers the 5th to 95th percentiles. Mean similarities and numbers of pairs: $0.529$ (865 pairs), $0.381$ (3,594), $0.177$ (29,012), and $0.140$ (155,334).}
    \label{fig:hierarchy-preservation}
\end{figure}

The shared latent geometry retains a graded relationship with the industry hierarchy (Fig.~\ref{fig:hierarchy-preservation}). Mean cosine similarity between SNI07 four-digit industries is $0.529$ within the same three-digit group, $0.381$ within the same two-digit division but different groups, $0.177$ within the same section but different divisions, and $0.140$ between different sections. Although the distributions overlap, this ordering shows that classificatory proximity remains visible alongside the economic relationships incorporated during training.

\subsubsection{Cross-version retrieval}

The shared latent representation also links industries across classification versions. For SNI02-to-SNI07, a corresponding code is the nearest neighbour in $71.8\%$ of the cases and appears among the ten nearest neighbours for $97.7\%$. The corresponding rates for SNI92-to-SNI02 are $88.3\%$ and $99.8\%$.

The original 384-dimensional sentence encoder performs better on these retrieval diagnostics (Table~\ref{tab:retrieval-table}). Mean average precision falls from $0.733$ to $0.700$ for SNI02-to-SNI07 and from $0.976$ to $0.926$ for SNI92-to-SNI02. The joint representation therefore retains substantial cross-version correspondence while accommodating the additional economic relations. Because classification concordances also guide training, these results describe alignment among known codes rather than retrieval for unseen industries.

\begin{table}[t]
\centering
\begin{tabular}{lrrrr}
\toprule
Direction & Metric & Sentence encoder & Joint & $\Delta$ \\
\midrule
SNI02 $\rightarrow$ SNI07 & MRR & 0.9322 & 0.8126 & -0.1196 \\
SNI02 $\rightarrow$ SNI07 & MAP & 0.7334 & 0.7003 & -0.0331 \\
SNI02 $\rightarrow$ SNI07 & Hit@1 & 0.9047 & 0.7179 & -0.1868 \\
SNI02 $\rightarrow$ SNI07 & Hit@10 & 0.9805 & 0.9767 & -0.0038 \\
SNI92 $\rightarrow$ SNI02 & MRR & 0.9920 & 0.9333 & -0.0587 \\
SNI92 $\rightarrow$ SNI02 & MAP & 0.9755 & 0.9256 & -0.0499 \\
SNI92 $\rightarrow$ SNI02 & Hit@1 & 0.9901 & 0.8832 & -0.1069 \\
\bottomrule
\end{tabular}
\caption{Cross-version retrieval: original sentence encoder (384 dimensions) versus joint representation (64 dimensions). MRR is mean reciprocal rank of the first valid successor; MAP is mean average precision over valid successors; Hit@$k$ is the fraction of source codes with at least one valid successor among the first $k$ retrieved codes. $\Delta$ is the joint minus sentence encoder.}
\label{tab:retrieval-table}
\end{table}

\subsubsection{The learned industry space}

\begin{figure}[t]
    \centering
    \includegraphics[width=\textwidth]
    {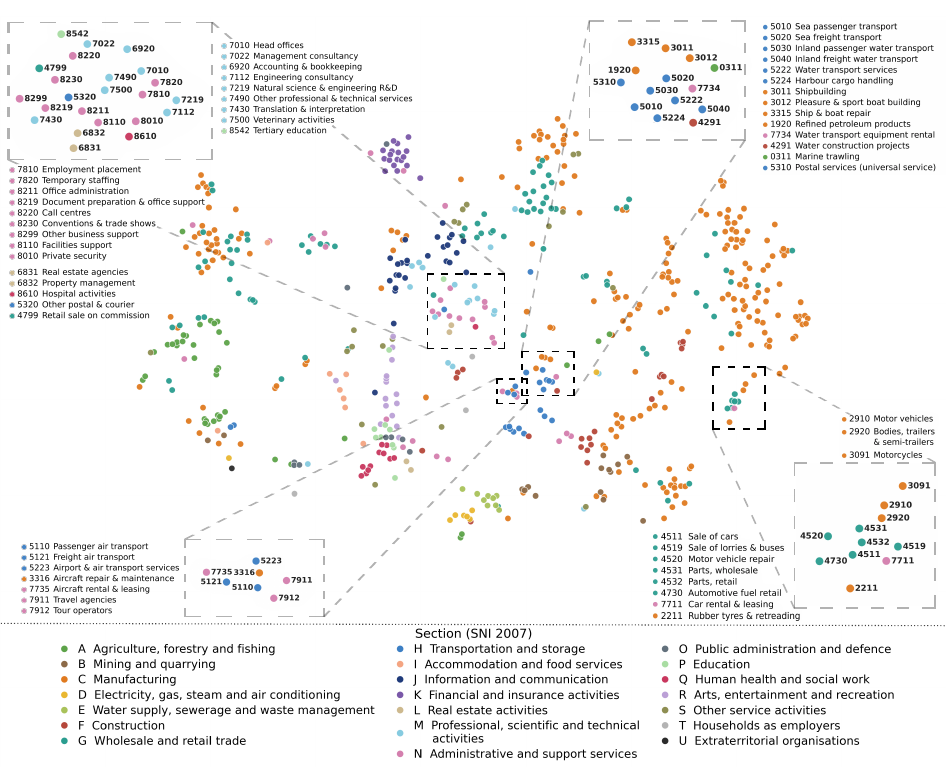}
    \caption{\textbf{The shared latent representation of industries.} Two-dimensional t-SNE projection of the embeddings of all 615 SNI07 industries (4-digit codes); colours denote SNI07 sections. Dashed frames mark example neighbourhoods. Each neighbourhood combines industries from several sections. Industry labels are abbreviated. The projection is used only for visualization; all quantitative analyses use the original latent geometry.}
    \label{fig:industry-space-tsne}
\end{figure}

A two-dimensional t-SNE projection of the 615 SNI07 four-digit industries shows one organization of the shared latent representation (Fig.~\ref{fig:industry-space-tsne}). Colours indicate SNI07 sections. The example neighbourhoods marked in the figure each combine industries from several sections. In the original latent geometry, the SNI07 section silhouette score is $-0.0461$, indicating that sections overlap rather than forming distinct clusters.

\subsection{Opportunity density and regional development outcomes}
\label{sec:results-opportunity-spaces}

We next assess whether the learned geometry captures industrial conditions associated with regional development. What we call opportunity density measures a focal industry's cosine similarity to a municipality's existing industries, weighted by their log employment (excluding the focal industry itself). The resulting regional profile across industries describes the municipality's regional opportunity structure.

We then relate opportunity density to subsequent industry entry, industry exit, and startup formation, and in the Supporting Information to positive employment and wage growth. Estimates are calculated separately for the three classification periods and expressed per one-standard-deviation increase in density. The main models include municipality$\times$year and industry fixed effects, so associations compare industries within the same municipality and year, after accounting for persistent industry differences. Standard errors are clustered by municipality and industry (Materials and Methods). Binary-outcome coefficients are linear associations in percentage points, rather than causal effects or changes in predicted probabilities for individual observations. The Supporting Information, Table~\ref{si:tab:regional-samples} reports sample sizes, baseline rates, and period estimates.

\subsubsection{Industry entry}

\begin{figure}[t]
    \centering
    \includegraphics[width=\textwidth]{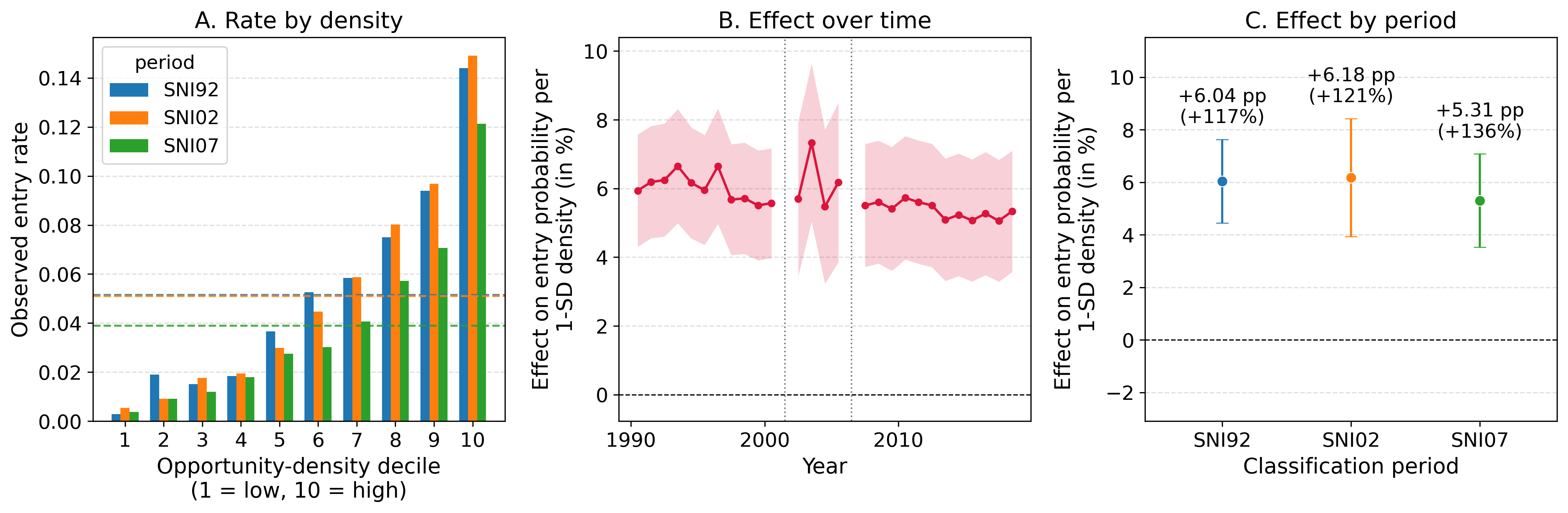}
\caption{\textbf{Opportunity density and regional industry entry.}
Panel A shows mean entry probability (0--1 scale) by within-period
density decile; coloured horizontal dashed lines show baseline rates.
Panel B shows year-specific coefficients with 95\% confidence intervals;
dotted vertical lines mark classification changes. Panel C shows period
coefficients with 95\% confidence intervals. Annotations give effects
in percentage points and, in parentheses, as percentages of the baseline rate. Axes
labelled ``Effect'' and ``in \%'' report percentage-point associations
per one-standard-deviation increase in density, using the standard
deviation pooled across periods. Candidate-panel sizes are
$N=988\,126$ (SNI92), $N=353\,657$ (SNI02), and $N=1\,266\,700$
(SNI07) municipality--industry--year observations. Models include
municipality$\times$year and industry fixed effects; year-specific
coefficients come from density$\times$base-year interactions in the
same model. Standard errors are clustered by municipality and industry.}
    \label{fig:industry-entry}
\end{figure}

Higher opportunity density is associated with industry entry in all three classification periods (Fig.~\ref{fig:industry-entry}). Observed entry rates rise across density deciles. In the adjusted models, a one-standard-deviation increase in density is associated with an annual entry probability higher by $6.04$ percentage points during SNI92 (95\% CI $4.44$--$7.63$), $6.18$ during SNI02 ($3.94$--$8.42$), and $5.31$ during SNI07 ($3.53$--$7.08$; all $p<0.001$). For context, baseline entry rates are $5.16\%$, $5.11\%$, and $3.90\%$, respectively. Year-specific coefficients are positive in every base year. The association therefore recurs across periods and years, linking the appearance of local activity to the existing regional industry portfolio.

\subsubsection{Industry exit}

\begin{figure}[t]
    \centering
    \includegraphics[width=\textwidth]{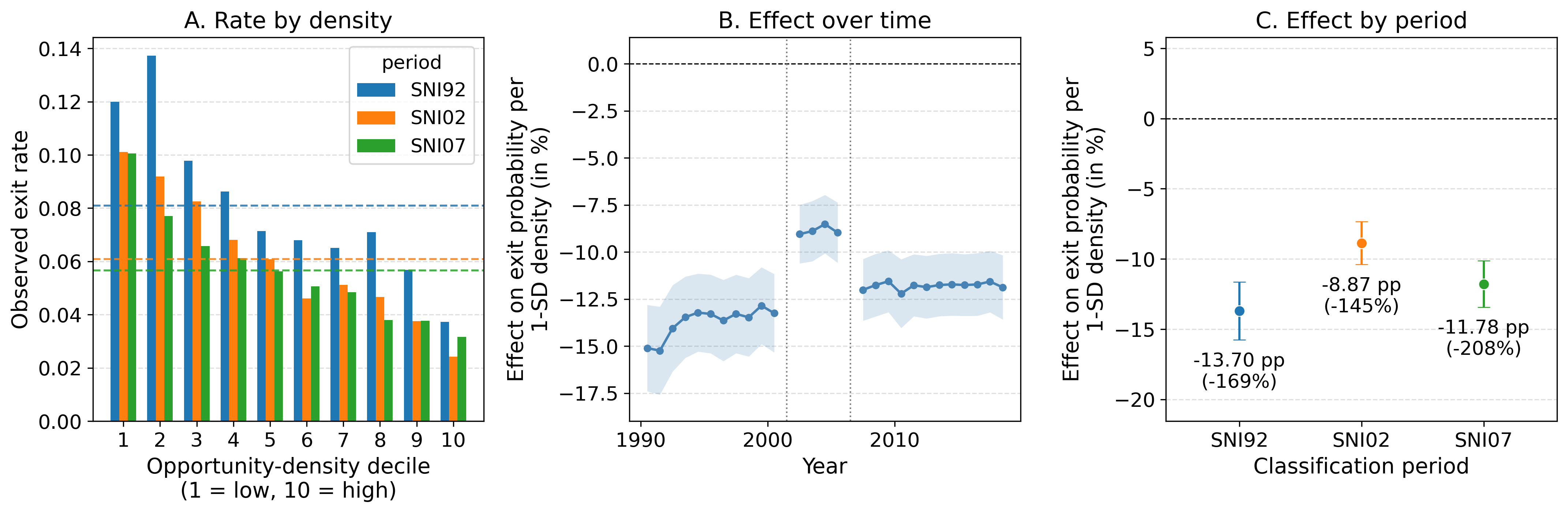}
\caption{\textbf{Opportunity density and regional industry exit.}
Panel A shows mean exit probability (0--1 scale) by within-period
density decile; coloured horizontal dashed lines show baseline rates.
Panel B shows year-specific coefficients with 95\% confidence intervals;
dotted vertical lines mark classification changes. Panel C shows period
coefficients with 95\% confidence intervals. Annotations give effects
in percentage points and, in parentheses, as percentages of the baseline rate. Axes
labelled ``Effect'' and ``in \%'' report percentage-point associations
per one-standard-deviation increase in density, using the standard
deviation pooled across periods. Candidate-panel sizes are
$N=622\,823$ (SNI92), $N=242\,582$ (SNI02), and $N=873\,496$
(SNI07) municipality--industry--year observations. The SNI92 sample
contains 289 municipalities; the other samples contain 290. Models
include municipality$\times$year and industry fixed effects;
year-specific coefficients come from density$\times$base-year
interactions in the same model. Standard errors are clustered by
municipality and industry.}
    \label{fig:industry-exit}
\end{figure}

Higher opportunity density is also associated with lower industry exit rates (Fig.~\ref{fig:industry-exit}). The adjusted annual exit probability is lower by $13.70$ percentage points per standard deviation of density in SNI92 (95\% CI $11.63$--$15.77$), $8.87$ in SNI02 ($7.33$--$10.40$), and $11.78$ in SNI07 ($10.14$--$13.42$; all $p<0.001$), against baseline exit rates of $8.11\%$, $6.10\%$, and $5.67\%$. Year-specific coefficients are negative in every base year. Together, the entry and exit results link opportunity density both to the emergence of local industrial activity and to its continued presence.

\subsubsection{Startup formation}
\label{sec:results-start-up}

The association also extends to startup formation: the founding of new, single-establishment firms with at most ten employees, excluding mergers and continuations (Materials and Methods). This outcome occurs in only $0.71\%$--$0.92\%$ of candidate municipality--industry--year observations, making it considerably rarer than industry entry.

\begin{figure}[t]
    \centering
    \includegraphics[width=\textwidth]{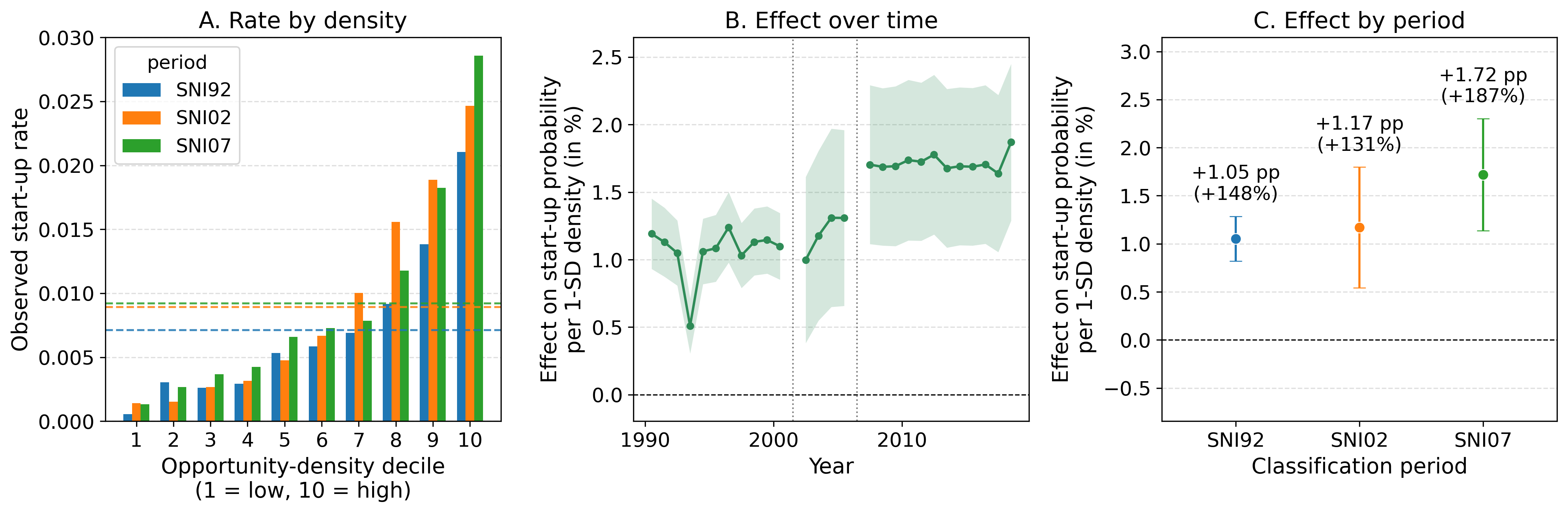}
\caption{\textbf{Opportunity density and startup formation.}
Panel A shows mean formation probability (0--1 scale) by within-period
density decile; coloured horizontal dashed lines show baseline rates.
Panels B and C show year-specific and period coefficients, respectively,
with 95\% confidence intervals. Effects are percentage points per
one-standard-deviation increase in density, using the standard
deviation pooled across periods; dotted vertical lines mark
classification changes. Panel C annotations give effects in percentage
points and, in parentheses, as percentages of baseline rates. Candidate-panel sizes are
$N=988\,126$ (SNI92), $N=353\,657$ (SNI02), and $N=1\,266\,700$
(SNI07) municipality--industry--year observations. Startups are newly
founded single-establishment firms with at most ten employees
(Materials and Methods). Models include municipality$\times$year and
industry fixed effects; year-specific coefficients come from
density$\times$base-year interactions in the same model. Standard
errors are clustered by municipality and industry. The smaller
coefficient for base year 1993 may reflect incomplete firm-demography
coding in outcome year 1994. The plot's ``start-up'' labels refer to
startup formation; ``Effect'' and ``in \%'' denote percentage-point
associations.}
    \label{fig:startup-formation}
\end{figure}

A one-standard-deviation increase in opportunity density is associated with an annual probability of startup formation higher by $1.05$ percentage points in SNI92 (95\% CI $0.82$--$1.29$), $1.17$ in SNI02 ($0.54$--$1.80$), and $1.72$ in SNI07 ($1.14$--$2.30$; all $p<0.001$; Fig.~\ref{fig:startup-formation}). Year-specific coefficients are positive in every base year. Opportunity density is thus informative about new firm founding as well as the appearance and continued presence of industry-level employment.

\subsubsection{Employment and wage growth}
\label{sec:results-growth}

We also examined whether opportunity density is associated with positive employment and wage growth. These associations are small relative to baseline rates ($4$--$21\%$) and do not remain positive and distinguishable from zero once labour-mobility density is included; the SNI07 wage-growth association reverses sign (Supporting Information, Section~\ref{si:subsec:growth}). We therefore focus on industry entry, industry exit, and startup formation.

\subsubsection{Spatial and temporal hold-out}
\label{sec:results-holdout}

The relational sources used in training and the regional outcomes partly derive from the same register data. We therefore re-estimate the main models with representations retrained without the municipalities or years in which density is evaluated (Materials and Methods; Supporting Information, Tables~\ref{si:tab:holdout-spatial}--\ref{si:tab:holdout-seeds}).

In the spatial hold-out, municipalities are divided into five folds, and the density of each municipality is calculated from a representation trained without the labour mobility and common ownership observed in its fold. The associations remain of similar size: $4.02$--$5.42$ percentage points for industry entry ($76$--$90\%$ of the main estimates), $-13.83$ to $-9.08$ for industry exit ($101$--$102\%$), and $0.97$--$1.40$ for startup formation ($82$--$92\%$; all $p<0.01$). Across three random assignments of municipalities to folds, the coefficients differ by at most $0.3$ percentage points.

In the temporal hold-out, representations are trained only on register data up to the year preceding the explanatory year, and densities for 2016--2018 are related to outcomes in 2017--2019. A one-standard-deviation increase in density is associated with an entry probability higher by $4.05$ percentage points (95\% CI $2.18$--$5.91$), an exit probability lower by $10.84$ ($9.23$--$12.46$), and a startup-formation probability higher by $1.37$ ($0.67$--$2.06$). These coefficients are $77\%$, $97\%$, and $75\%$ of those of the main representation on the same observations. Across ten representations trained from perturbed initializations, the standard deviations of the coefficients are at most $0.17$ percentage points, less than a fifth of their standard errors.

\subsubsection{Opportunity density and the individual relational sources}

\begin{figure}[t]
    \centering
    \includegraphics[width=\textwidth]{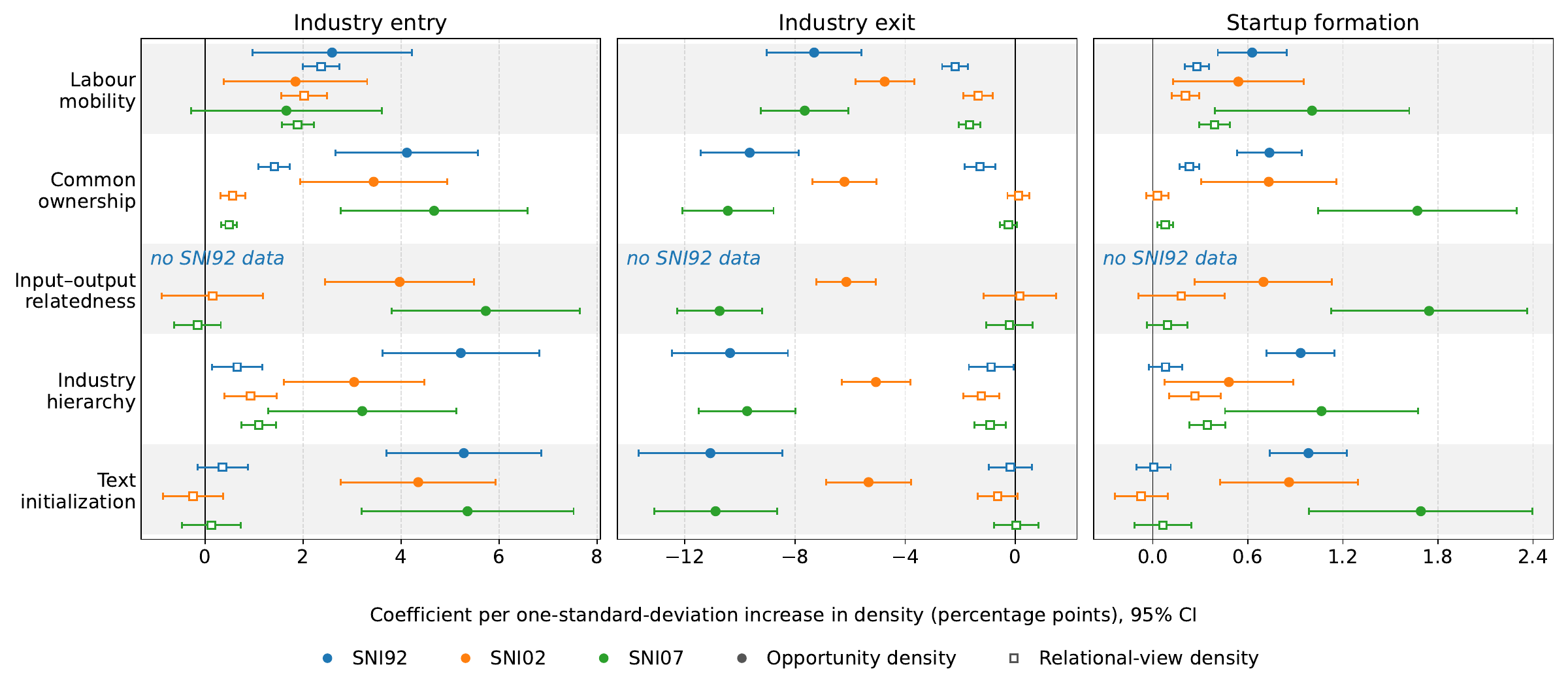}
\caption{\textbf{Opportunity density and relational-source densities in
multiple regressions.} Each row and period shows one linear probability
model with opportunity density (filled circle) and one relational-source
density or the untrained text initialization (open square). The 42
models cover industry entry, industry exit, and startup formation.
Coefficients are percentage points per standard deviation of each
density, standardized within the classification period; bars show
95\% confidence intervals. The candidate-panel sizes for SNI92,
SNI02, and SNI07, respectively, are $N=988\,126$, $353\,657$, and
$1\,266\,700$ for entry; $N=622\,823$, $242\,582$, and $873\,496$
for exit; and $N=988\,126$, $353\,657$, and $1\,266\,700$ for
startup formation. Here $N$ counts municipality--industry--year
observations used for each outcome-period comparison, not independent
model estimates. Models include municipality$\times$year and industry
fixed effects; standard errors are clustered by municipality and
industry. Colours mark classification periods; input--output
relatedness is unavailable for SNI92. Estimates are reported in
the Supporting Information, Table~\ref{si:tab:multiple_regression}.}
    \label{fig:multiple-regression}
\end{figure}

To assess whether the joint representation carries information beyond its individual sources, we estimate multiple regressions that include opportunity density together with the density derived from one relational source, or from the untrained text initialization, using the same fixed effects and candidate panels (Fig.~\ref{fig:multiple-regression}; Supporting Information, Table~\ref{si:tab:multiple_regression}). Opportunity density has a 95\% confidence interval excluding zero in 41 of the 42 models. Densities based on input--output relations and the text initialization have intervals including zero once opportunity density is included, while opportunity density retains coefficients of $3.97$--$5.73$ for entry, $-11.07$ to $-5.33$ for exit, and $0.70$--$1.74$ percentage points for startup formation. Common ownership and the industry hierarchy retain smaller associations of their own with industry entry ($0.49$--$1.41$ and $0.65$--$1.10$ percentage points). Hierarchy density is also associated with lower exit in all three periods and common-ownership density in SNI92 only; each is associated with startup formation in two of the three periods. In these models, opportunity density retains coefficients of $3.04$--$5.22$ for entry, $-10.43$ to $-5.06$ for exit, and $0.48$--$1.67$ for startup formation.

Labour mobility is the strongest complementary source. For industry entry, the coefficients are similar ($1.66$--$2.59$ for opportunity density and $1.89$--$2.37$ for labour-mobility density), although the opportunity-density interval includes zero in SNI07. For industry exit and startup formation, both densities remain associated with the outcomes. Opportunity density has the larger coefficient magnitudes for exit ($-7.64$ to $-4.74$ versus $-2.19$ to $-1.35$) and startup formation ($0.54$--$1.01$ versus $0.21$--$0.39$). Each density is scaled by its own within-period standard deviation, so these coefficient comparisons describe associations on their respective scales.

\section{Discussion}
In this study, we combine different sources of industry relations to learn a shared industry space. By taking regional employment profiles into account, we use this space to evaluate the industrial-structural component of regional opportunity spaces. A central result is that the learned industry space is neither a reproduction of any single source nor a simple average of them. Rather, it captures a distinct organization of industries that cannot be reduced to any one of the underlying sources. The relational information derived from the different sources shares some broad structure, but their relatively low rank correlations, mutual information, and nearest-neighbour overlap show that they relate individual industries differently. During learning, the shared representation becomes substantially more aligned with labour mobility, common ownership, and input--output relations, while at the same time becoming less closely aligned with the formal industry hierarchy. The resulting geometry therefore reflects a balance between shared and complementary information contained in the different relational sources.

This balancing is also visible in the way the learned space relates to the industry classification. The hierarchy remains clearly present: mean cosine similarity declines monotonically with increasing distance between industries in the classification tree. At the same time, the weaker correspondence between cosine distance and classification-tree distance shows that the additional economic information repositions industries relative to a purely classificatory representation. Sections therefore remain visible as broad structure without forming isolated clusters. This is an important property of the shared representation: it preserves meaningful classificatory organization while allowing economic relations from other sources to alter which industries are positioned close to one another.

A further feature of the framework is that the learned industry space incorporates not only direct relations between industries but also higher-order relational structure identified through graph diffusion. By propagating relations through intermediate industries, diffusion captures second- and higher-order connections that are not visible from direct links alone. This is potentially important for understanding the role of intermediary industries that connect otherwise more weakly related parts of the industry structure. Such positions may be relevant to gatekeeping or brokerage functions, through which industries mediate access to different pools of skills, knowledge, production relations, or organizational resources~\cite{broekelCriticalLinksKnowledge2018}. The present framework does not identify such gatekeeping mechanisms directly, but the higher-order relational structure it captures provides a basis for examining them in future work.

The classification concordances also allow industries from SNI92, SNI02, and SNI07 to share the same latent space. Using these concordances to identify corresponding industries across classification versions, we find that at least one corresponding industry appears among the ten nearest neighbours for 99.8\% of SNI92 industries in SNI02 and 97.7\% of SNI02 industries in SNI07. The joint representation performs somewhat less well on these retrieval diagnostics than the original text representation, again reflecting the trade-off introduced by incorporating additional economic information. Nevertheless, the high cross-version correspondence provides a practical bridge across classification changes, making it possible to study industry development over a much longer period of time.

The regional evaluation provides the main empirical test of whether the learned geometry contains information relevant to regional development. Opportunity density shows a strong gradient across all three outcomes. Industry entry and startup formation increase sharply at higher levels of opportunity density, while industry exit declines. Entry and startup formation are related (a new industry can arrive through a new firm), but they also capture different events. The consistency across both outcomes, as well as industry exit, provides a broader indication that opportunity density reflects conditions associated with the emergence and persistence of regional industrial activity. Across classification periods, the associations are large relative to the corresponding baseline rates and retain the same direction in every reported year: positive for industry entry and startup formation and negative for industry exit. They also persist, with similar magnitudes, when the representation is trained without the municipalities or years in which density is evaluated, and they vary little across training runs.

Multiple regressions including the individual relational sources further illustrate the value of the joint representation. Opportunity density retains associations with industry entry, industry exit, and startup formation in almost all models that also contain a density from one individual source or the untrained text initialization (the exception is industry entry in SNI07 when labour-mobility density is included). Densities based on input--output relations or text initialization have confidence intervals including zero once opportunity density is accounted for. Labour mobility is the main complementary source: it remains associated with all three outcomes and is about as strongly associated with industry entry as opportunity density, consistent with the prominent role of skill relatedness in the regional diversification literature~\cite{neffkeSkillRelatednessFirm2013,neffkeHowRegionsDiversify2011}. For industry exit and startup formation, opportunity density shows larger coefficient magnitudes. These comparisons suggest that the joint representation retains information beyond most individual sources, while labour mobility retains information about industry entry that the learned geometry does not fully absorb.

The shared latent representation also provides analytical possibilities beyond the opportunity-density measure used here. Its two-dimensional t-SNE projection offers an exploratory view of industrial neighbourhoods among SNI07 industries, although all quantitative analyses rely on the original 64-dimensional latent geometry rather than the projection. More importantly, the learned embeddings provide a general similarity structure that can be localized through regional industry portfolios. Opportunity density is one direct way of doing so, but future work could investigate other measures derived from the same latent representation to characterize regional opportunity spaces, compare regional industry profiles, and examine how different parts of the industry space are represented within regions.

One limitation of the present framework is that it learns a single, static latent representation of the industry space. Regional industry relations might evolve, but the underlying latent industry geometry itself is held fixed. A natural extension would therefore allow industry embeddings, and thus the latent geometry, to evolve. Such an extension was beyond the scope of the present study because the temporal availability and quality of the heterogeneous data sources over thirty years differ substantially. With more consistent longitudinal information, dynamic representations could indicate changes in regional industry relations.

More broadly, the framework illustrates how machine learning methods (and in particular, representation learning) can be used to operationalize latent concepts in economic geography and regional studies. Its architecture is designed not only to integrate heterogeneous relational information, but also to produce an information-fused similarity structure that can support both the analysis of industry relations and their regional evaluation. In this respect, the framework relates to a broader line of work using machine learning to extract meaningful representations from heterogeneous data sources in geographical and regional applications \citep[see also][]{astromEnhancingCarbonEmission2025, Stark2026TextLifeTrajectories}. Future extensions could incorporate additional relational sources capturing, for instance, market conditions or institutional architectures. Furthermore, by focusing on more recent periods for which richer data are available, temporally evolving latent representations could be developed, allowing co-evolutionary processes with regional opportunity spaces to be analysed. For regional policymakers, such representations could provide a diagnostic basis for exploring how potential activities relate to existing regional industry portfolios and for comparing regional opportunity structures.

\section{Materials and Methods}
\label{sec:methods}

Our framework combines heterogeneous industry relations through multi-view representation learning, then uses the learned geometry to measure opportunity density in regional employment portfolios. Its defining features are separate diffusion targets for each source, one shared cosine geometry across sources and classification levels, and log-employment-weighted regional localization. Detailed derivations and implementation settings are provided in the Supporting Information, Section~\ref{si:sec:methods}.

\subsection{Data and relational sources}
\label{subsec:source-specific-relations}

We use Swedish employment-register data for 1990--2019 and three versions of the Standard Industrial Classification: SNI92, SNI02, and SNI07~\cite{statisticsswedenscbMIS200722007,europeancommissionNACERev22008}. Four-digit industries are the units of representation; three-digit groups, two-digit divisions, and sections provide their hierarchical context. Each code remains specific to its classification version, while official concordances connect codes across successive versions. This preserves classification differences without treating recoding as economic change.

Labour mobility records annual worker movements between industries within each classification period~\cite{peterfrykblomMetodOchData2021,mondaniEvolvingNetworkLabor2017}. Following the skill-relatedness approach, we compare observed and expected worker flows~\cite{neffkeSkillRelatednessFirm2013}. Expected flows are estimated by Poisson regression using industry employment, growth, and earnings. We add one to observed and expected counts before taking their ratio, then average the two directions. Pairs require at least ten pooled moves. Common ownership records industry co-occurrence within enterprises, normalized by the industries' total co-occurrence counts. Each enterprise--year contributes once per industry pair; pairs require three such observations, and enterprise--years spanning more than 30 industries are excluded.

Input--output relations use Swedish two-digit tables from Statistics Sweden and Eurostat for SNI07, and the World Input--Output Database for SNI02~\cite{statisticsswedenInputOutputTables2019,eurostat_suiot,timmerIllustratedUserGuide2015}. Source years are 2008--2016, 2010--2019, and 1995, 2000, and 2005, respectively. Flows are pooled within each source, symmetrized, and divided by the combined inflows and outflows of the two industries. Aggregated source codes are distributed across their constituent division pairs; overlapping SNI07 measures are averaged. Input--output relations retain their two-digit resolution, with no SNI92 source. Classification information supplies two further constraints: bidirectional parent--child hierarchy links and concordances that distribute weight equally across each code's valid counterparts.

\subsection{Multi-scale relational targets}
\label{subsec:diffusion-targets}

Each relational source is represented as a weighted graph and row-normalized to obtain a transition matrix $P^{(\ell)}$. Graph diffusion captures direct and indirect connectivity at different scales~\cite{coifmanDiffusionMaps2006,gasteigerDiffusionImprovesGraph2019}. We use powers of the transition matrix as scale-specific relational targets:
\begin{equation}
T^{(\ell,s)}=\left(P^{(\ell)}\right)^s.
\label{eq:layer-diffusion}
\end{equation}
Direct links correspond to $s=1$; higher scales incorporate paths through intermediate industries. Labour mobility, common ownership, and hierarchy contribute to direct and higher-order structure. Input--output and classification concordances contribute as direct relations. Diffusion is performed within each source, and its scale-specific targets remain separate during training. Thus, multi-view data fusion occurs through joint learning rather than by averaging the input graphs. The resulting matrices serve as training targets; we do not extract diffusion-map coordinates.

The direct hierarchy target is an ordinal constraint on SNI07 four-digit industries. It orders mean similarities from the same three-digit group, through the same division and section, to different sections. A margin loss penalizes violations between adjacent tiers. This target preserves hierarchy as an ordering rather than treating it as a probability distribution; higher-scale hierarchy targets remain categorical.

\subsection{Learning a shared latent geometry}
\label{subsec:learning-opportunity-space}

Official industry descriptions provide semantic initialization through the frozen \texttt{all-\allowbreak MiniLM-\allowbreak L6-\allowbreak v2} sentence encoder~\cite{wangMiniLMDeepSelfAttention2020} using the Sentence-BERT approach~\cite{reimersSentenceBERTSentenceEmbeddings2019}. We reduce its 384-dimensional outputs to 64 dimensions via principal component analysis~\cite{jolliffePrincipalComponentAnalysis2025}. Training then adjusts the four-digit industry embeddings directly. Higher-level codes are represented by the flat mean of their four-digit descendants within the same classification version. Consequently, relations observed at different classification levels constrain the same underlying industry embeddings.

The embeddings define a shared latent similarity matrix $S_{ij}(Z)=\cos(\widetilde z_i,\widetilde z_j)$, including these derived higher-level representations. Each target uses the relevant part of this matrix, with no source-specific projection. For categorical targets, a row-wise softmax converts cosine scores into latent similarity distributions using a learned target-specific temperature. Self-comparisons are excluded, target rows are normalized over the same support, and rows without target mass are omitted. Labour mobility, common ownership, and input--output targets use Kullback--Leibler divergence~\cite{kullbackInformationSufficiency1951}; categorical hierarchy and classification-concordance targets use cross-entropy. The ordinal hierarchy loss acts directly on temperature-scaled cosine scores, without softmax.

All targets jointly refine the same latent geometry. At training epoch $e$, the objective is
\begin{equation}
\mathcal{L}_e=\sum_q w_{q,e}\max\!\left(\ell_{q,e}-h_q,0\right),
\label{eq:joint-loss}
\end{equation}
where $\ell_{q,e}$ is the current target loss, $w_{q,e}$ its weight, and $h_q=0.2\,b_q$ its saturation threshold, with $b_q$ the target's loss under an equal-score prediction. Initial weights divide a budget within each source family in proportion to $b_q^{-1}$; the budgets are 0.30 for labour mobility, 0.25 for input--output relatedness, 0.125 for common ownership, and 0.10 each for the hierarchy and classification concordances. This prevents adding diffusion scales from automatically increasing a family's initial weight. Moving-average losses subsequently adjust the weights, while saturation stops targets below their threshold from contributing further gradients.

Backpropagation~\cite{rumelhartLearningRepresentationsBackpropagating1986} differentiates the joint objective through the cosine similarities and target-specific losses in one backward pass. Adam~\cite{kingma2015adam} uses the resulting gradients to update the industry embeddings and target temperatures together over 500 full-batch epochs with learning rate $10^{-2}$. Gradients through higher-level means reach their constituent four-digit embeddings. The relational targets, sentence encoder, and aggregation rule remain fixed, while weighting statistics are updated outside backpropagation. Full specifications are given in Supporting Information, Section~\ref{si:sec:methods}; the implementation is available at \url{https://github.com/PhilippStark/LatentIndustryRepresentations/tree/v1.0.0} (release v1.0.0, commit 371bb81).

\subsection{Evaluation of the representation}
\label{subsec:embedding-evaluation}

We compare relational sources at the common SNI07 two-digit level using Spearman rank correlation, Jaccard overlap of the ten nearest neighbours, centered kernel alignment~\cite{cortesAlgorithmsLearningKernels2012}, and nearest-neighbour mutual-information estimates~\cite{kraskovEstimatingMutualInformation2004}. The latter two summarize matrix alignment and statistical dependence, respectively. Missing pairs are zero-filled for kernel alignment.

We assess reconstruction using Spearman correlations between learned cosine similarities and the observed relations. Input--output reconstruction is evaluated for SNI07 using two-digit hub similarities and, separately, four-digit similarities averaged to division pairs. Hierarchy preservation is summarized by the Spearman correlation between cosine distance and classification-tree distance (1 for the same three-digit group to 4 for different sections). Because 82\% of all SNI07 pairs lie in different sections, the correlation is computed on pairs balanced across the four tiers: all 865 same-group and 3,594 same-division pairs, plus 5,000 pairs drawn at random with a fixed seed from each of the same-section and different-section tiers. Mean similarities by tier use all pairs. Separation of SNI07 sections is summarized by the cosine-distance silhouette score~\cite{rousseeuwSilhouettesGraphicalAid1987}. Cross-version retrieval ranks candidate successors by cosine similarity, and reports mean reciprocal rank, mean average precision, and Hit@$k$. The last measures whether at least one valid successor appears among the first $k$ retrieved codes. The baseline is the original 384-dimensional sentence encoder, before PCA; source-specific evaluation KL divergence uses a fixed temperature distinct from training temperatures (Supporting Information, Table~\ref{si:tab:source-period-metrics}).

These are transductive diagnostics because the underlying relations also guide training. The t-SNE projection~\cite{vandermaatenVisualizingDataUsing2008} serves only for visualization; quantitative analyses use the original latent geometry. Regional outcomes provide a further assessment of empirical relevance, but their observation periods overlap some training inputs. Spatial and temporal hold-out checks therefore re-estimate the regional models with representations trained without the evaluated municipalities or years (Section~\ref{subsubsec:regional_regression}). The regional models support association claims rather than causal claims.

\subsection{Opportunity density and regional outcomes}
\label{subsubsec:regional_opportunity_density}

Relatedness-density approaches connect an activity to the activities already present in a location~\cite{hidalgoProductSpaceConditions2007,neffkeHowRegionsDiversify2011}. Here, we combine learned cosine similarities with log-employment weights. Let $E_{mit}$ denote employment in industry $i$, municipality $m$, and year $t$. We localize the learned geometry through opportunity density for a focal industry $j$:
\begin{equation}
D_{mjt}=\frac{\sum_{i\ne j}\log(1+E_{mit})\cos(z_i,z_j)}{\sum_{i\ne j}\log(1+E_{mit})}.
\label{eq:opportunity-density}
\end{equation}
The focal industry is excluded, and zero total weight returns zero. Log-employment weights reduce the dominance of the largest local industries. The density profile across industries describes the regional opportunity structure, restricted to its industrial-structural component.

The regional panel aggregates workplace employment by municipality, four-digit industry, and year, with municipal boundaries harmonized over time. We relate density in year $t$ to outcomes in $t+1$, excluding transitions across classification changes. Explanatory years are 1990--2000 for SNI92, 2002--2005 for SNI02, and 2007--2018 for SNI07.

Industry entry is evaluated among industries absent in year $t$ and occurs when the industry has positive employment in $t+1$. Exit is evaluated among industries present in $t$ and occurs when the industry has no employment in $t+1$. Our identification of new firms draws on Swedish register studies~\cite{anderssonCharacteristicsPerformanceNew2013,grillitschDoesTimingIntegrating2021}. We evaluate startup formation among previously absent industries, requiring a newly founded, single-establishment firm with at most ten employees and excluding mergers and continuations. It measures firm founding rather than subsequent startup growth.

Employment and wage growth are annual changes in the inverse hyperbolic sine of employment and of mean labour income, respectively. Employment-growth observations require employment in either year; wage-growth observations require more than five workers in both years. The Supporting Information, Figs.~\ref{si:fig:si-growth-density} and~\ref{si:fig:si-wage-growth} use binary indicators of positive growth and the main opportunity-density specification.

\subsection{Regional estimation and comparisons}
\label{subsubsec:regional_regression}

For each outcome and classification period, we estimate linear probability models
\begin{equation}
Y_{mj,t+1}=\beta D^*_{mjt}+\alpha_{mt}+\gamma_j+\varepsilon_{mj,t+1},
\label{eq:regional-main}
\end{equation}
where $D^*_{mjt}$ is opportunity density divided by its standard deviation over the outcome-specific candidate panel pooled across classification periods. The terms $\alpha_{mt}$ and $\gamma_j$ are municipality$\times$year and industry fixed effects. Municipality$\times$year effects absorb variation common to a municipality in a given year, such as total employment, the number of active industries, and the local business cycle. The coefficient is identified from differences across industries within the same municipality and year, net of persistent industry differences. Because the candidate sets are unbalanced, the fixed effects are absorbed by alternating projections iterated to convergence, after removing singleton observations.

Opportunity density depends on each industry's position in the latent space, motivating allowance for residual dependence across municipalities for the same industry as well as within municipalities. Standard errors are clustered by municipality and industry~\cite{cameronRobustInferenceMultiway2011}. Confidence intervals and $p$-values use a $t$ distribution with $\min(G_{\mathrm{municipality}},G_{\mathrm{industry}})-1$ degrees of freedom, where $G$ denotes the number of clusters; $p$-values below 0.001 are reported as $p<0.001$. Year-specific coefficients are estimated in the same model by interacting density with base-year indicators. Binary-outcome coefficients are reported in percentage points, alongside 95\% confidence intervals and ratios to observed baseline rates. These ratios are scale comparisons, not relative risks. Raw density-decile rates are descriptive.

Robustness checks replace log-employment weights with raw employment and compare arithmetic with geometric aggregation (Supporting Information, Table~\ref{si:tab:density_robustness}). Geometric measures first map cosine similarities to the unit interval. We also re-estimate the entry, exit, and startup-formation models with additive municipality, year, and industry fixed effects and with municipality$\times$industry and year fixed effects (Supporting Information, Table~\ref{si:tab:fe_robustness} and Fig.~\ref{si:fig:fe_robustness_annual}). The latter specification yields intervals including zero for all three outcomes in the short SNI02 period.

Hold-out checks retrain the representation without the municipalities or years in which density is evaluated, keeping all other settings. For the spatial hold-out, the 290 municipalities are divided into five folds, stratified by employment size. For each fold, labour mobility and common ownership are rebuilt without the person-years employed there, and the representation is retrained; density in each municipality uses the representation that excluded it. Each retrained representation implies its own density level for every industry, so these pooled models include industry$\times$fold instead of industry fixed effects. For the temporal hold-out, labour mobility, common ownership, and input--output relations are restricted to register years up to 2015, 2016, or 2017, and density in the following year is related to outcomes one year later, with industry$\times$year fixed effects. Training stability is assessed with ten representations trained from randomly perturbed initializations (Supporting Information).

To assess whether opportunity density carries information beyond the individual relational sources, we construct a density for each source with Eq.~\eqref{eq:opportunity-density}, replacing $\cos(z_i,z_j)$ with the source's relation between industries $i$ and $j$: the row-normalized labour-mobility and common-ownership relations used in training; the input--output relations of the industries' two-digit divisions (zero within a division; unavailable for SNI92); the classification-tree similarity (3 for the same three-digit group, 2 for the same division but different groups, 1 for the same section but different divisions, 0 otherwise); and the cosine similarity of the untrained text initialization (PCA, 64 dimensions). For each outcome, period, and source we estimate
\begin{equation}
\begin{split}
Y_{mj,t+1}={}&\beta_O D^{O*}_{mjt}+\beta_V D^{V*}_{mjt}\\
&+\alpha_{mt}+\gamma_j+\varepsilon_{mj,t+1},
\end{split}
\label{eq:regional-multiple}
\end{equation}
with opportunity density $D^{O*}$ and the source's density $D^{V*}$ each divided by its own standard deviation within the classification period. The fixed effects, clustering, and candidate panels are the same as above. The coefficient $\beta_O$ measures the association of opportunity density holding the source's density constant, and vice versa. Within-period scaling differs from the pooled scaling in the main models, so coefficient magnitudes across these two analyses are not directly comparable. Comparisons between the two densities within a multiple regression are also conditional on their respective standard deviations.

\section*{Acknowledgments}
This work was supported by FORMAS (grant no. 2022-153657) and seed funding from the AI Lund Initiative at Lund University through the project ``Temporal Harmonization of Industry Classifications with Swedish Register Data.'' The work of A.S. was partially supported by eSSENCE (grant no. 156938) and the Swedish National Space Agency (grant no. 2025-00016). The computations were enabled by resources provided by the National Academic Infrastructure for Supercomputing in Sweden (NAISS), partially funded by the Swedish Research Council through grant agreement no. 2022-06725, and by LUNARC, the Centre for Scientific and Technical Computing at Lund University (using COSMOS).

\section*{Data availability}
Data supporting the analyses, including the evaluation datasets, learned industry embeddings, and matrices representing the relational sources, are available at \url{https://github.com/PhilippStark/LatentIndustryRepresentations/tree/v1.0.0} (release v1.0.0, commit 371bb81). The repository contains all analysis and implementation code and accompanying documentation. The underlying Swedish register data were provided by Statistics Sweden (SCB) for the project ‘Regional tillväxt mot alla odds’ under agreement no. 260875/800 382-4. Access is restricted to authorized research use; the authors cannot redistribute the record-level data. Researchers seeking access must apply directly to SCB. SCB authorized disclosure for this specified research purpose following its confidentiality assessment, which considers risks to individuals and compliance with applicable data-protection and ethical-review requirements.

\section*{Author contributions}
All authors conceived the study. P.S. and M.G. developed the conceptual framing. P.S. led the development of the machine-learning methodology in collaboration with A.S. P.S. collected and processed the data, implemented the computational methods, and performed the analyses. P.S. and M.G. designed the regional evaluation. All authors contributed to the interpretation of the results and the development of the manuscript. A.S., O.H., and M.G. supervised the research. P.S. drafted the manuscript, and all authors critically revised and approved the final version.

\section*{Competing interests}
The authors declare no competing interests.

\bibliographystyle{unsrtnat-preprint}
\bibliography{references}

\clearpage
\appendix
\setcounter{section}{0}\setcounter{figure}{0}\setcounter{table}{0}\setcounter{equation}{0}
\renewcommand{\thesection}{S\arabic{section}}
\renewcommand{\thefigure}{S\arabic{figure}}
\renewcommand{\thetable}{S\arabic{table}}
\renewcommand{\theequation}{S\arabic{equation}}
\renewcommand{\theHsection}{S\arabic{section}}
\renewcommand{\theHfigure}{S\arabic{figure}}
\renewcommand{\theHtable}{S\arabic{table}}
\renewcommand{\theHequation}{S\arabic{equation}}
\floatplacement{table}{H}
\floatplacement{figure}{H}

\begin{center}
{\LARGE\bfseries Supporting Information}\\[0.6em]
{\large Multi-View Representation Learning for Regional Opportunity Spaces and Industrial Path Development}
\end{center}
\vspace{1em}

\section{Supporting tables and figures}
\label{si:sec:supporting-results}

\begin{table}[H]
\centering
\caption{Source-wise reconstruction and concordance retrieval. The metric column identifies the quantity reported in the value column. Spearman correlations compare cosine similarity with observed relatedness, except for the hierarchy row, which compares cosine distance with ordinal tree distance on pairs balanced across the four hierarchy tiers (Section~\ref{si:subsec:embedding-evaluation}). Concordance values are mean reciprocal ranks (MRR), not correlations. Input--output reconstruction uses SNI07 two-digit hubs. Evaluation KL uses fixed temperature $\tau=0.05$ and is not a training loss. No KL is reported for the ordinal hierarchy target.}
\label{si:tab:source-period-metrics}
\begin{tabular}{lllrr}
\toprule
Relational source & Classification version & Metric & Value & Evaluation KL \\
\midrule
Labour mobility & SNI92 & Spearman $\rho$ & 0.6155 & 3.5867 \\
Labour mobility & SNI02 & Spearman $\rho$ & 0.6063 & 4.8891 \\
Labour mobility & SNI07 & Spearman $\rho$ & 0.5621 & 4.0219 \\
Common ownership & SNI92 & Spearman $\rho$ & 0.6926 & 2.3713 \\
Common ownership & SNI02 & Spearman $\rho$ & 0.7483 & 2.3264 \\
Common ownership & SNI07 & Spearman $\rho$ & 0.6936 & 1.9196 \\
Input--output relations & SNI07 & Spearman $\rho$ & 0.9110 & 3.0718 \\
Classification concordance & SNI92 $\rightarrow$ SNI02 & MRR & 0.9333 & 0.6391 \\
Classification concordance & SNI02 $\rightarrow$ SNI07 & MRR & 0.8126 & 2.1827 \\
Industry hierarchy & SNI07 & Distance $\rho$ & 0.3721 & -- \\
\bottomrule
\end{tabular}
\end{table}

\begin{table}[H]
\centering
\small
\setlength{\tabcolsep}{4pt}
\caption{Robustness of opportunity-density associations to employment weights and aggregation. Cells give coefficients in percentage points per one-standard-deviation increase in density from linear probability models with municipality$\times$year and industry fixed effects, estimated per classification period; standard errors clustered by municipality and industry in parentheses. Each density is scaled by its standard deviation over the outcome-specific candidate panel pooled across periods. $D^{\mathrm{A,log}}$ is the main arithmetic mean with log-employment weights. $D^{\mathrm{A}}$ uses raw employment; $D^{\mathrm{G}}$ and $D^{\mathrm{G,log}}$ are geometric means of rescaled similarities with raw and log employment. All signs are preserved across specifications. $^{*}p<0.1$, $^{**}p<0.05$, $^{***}p<0.01$.}
\label{si:tab:density_robustness}
\begin{tabular}{llcccc}
\toprule
Outcome & Period & $D^{\mathrm{A}}$ & \shortstack{$D^{\mathrm{A,log}}$\\(main)} & $D^{\mathrm{G}}$ & $D^{\mathrm{G,log}}$ \\
\midrule
\multirow{3}{*}{Industry entry}
 & SNI92 & $4.69^{***}$ (0.47) & $\mathbf{6.04^{***}}$ (0.81) & $5.17^{***}$ (0.53) & $6.48^{***}$ (0.89) \\
 & SNI02 & $3.77^{***}$ (0.47) & $\mathbf{6.18^{***}}$ (1.14) & $4.09^{***}$ (0.54) & $6.42^{***}$ (1.29) \\
 & SNI07 & $4.25^{***}$ (0.44) & $\mathbf{5.31^{***}}$ (0.90) & $4.73^{***}$ (0.50) & $5.60^{***}$ (1.03) \\
\addlinespace
\multirow{3}{*}{Industry exit}
 & SNI92 & $-5.42^{***}$ (0.54) & $\mathbf{-13.70^{***}}$ (1.05) & $-5.31^{***}$ (0.54) & $-13.92^{***}$ (1.08) \\
 & SNI02 & $-3.51^{***}$ (0.43) & $\mathbf{-8.87^{***}}$ (0.78) & $-3.45^{***}$ (0.43) & $-9.06^{***}$ (0.80) \\
 & SNI07 & $-5.41^{***}$ (0.47) & $\mathbf{-11.78^{***}}$ (0.84) & $-5.25^{***}$ (0.47) & $-11.80^{***}$ (0.84) \\
\addlinespace
\multirow{3}{*}{Startup formation}
 & SNI92 & $0.77^{***}$ (0.08) & $\mathbf{1.05^{***}}$ (0.12) & $0.85^{***}$ (0.09) & $1.14^{***}$ (0.13) \\
 & SNI02 & $0.67^{***}$ (0.13) & $\mathbf{1.17^{***}}$ (0.32) & $0.73^{***}$ (0.15) & $1.23^{***}$ (0.36) \\
 & SNI07 & $1.23^{***}$ (0.14) & $\mathbf{1.72^{***}}$ (0.30) & $1.37^{***}$ (0.16) & $1.85^{***}$ (0.33) \\
\bottomrule
\end{tabular}
\end{table}

\begin{table}[H]
\centering
\small
\setlength{\tabcolsep}{4pt}
\caption{Regional samples and main opportunity-density associations. Linear probability models per classification period include municipality$\times$year and industry fixed effects. Standard errors are clustered by municipality and industry; confidence intervals and $p$-values use a $t$ distribution with $\min(G_{\mathrm{municipality}},G_{\mathrm{industry}})-1$ degrees of freedom. Coefficients and intervals are percentage points per standard deviation of opportunity density, pooled across periods within each outcome; all $p<0.001$. Baseline rates are the observed outcome shares in the candidate samples. The final column gives the coefficient as a percentage of the baseline, not a relative risk. The SNI92 exit sample contains 289 municipalities; the other samples contain 290.}
\label{si:tab:regional-samples}
\label{si:tab:regional_results}
\begin{tabular}{llrrrrr}
\toprule
Outcome & Period & $N$ & \shortstack{Baseline\\(\%)} & Coefficient & 95\% interval & \shortstack{\% of\\baseline} \\
\midrule
\multirow{3}{*}{Industry entry} & SNI92 & 988\,126 & 5.16 & $6.04$ & [4.44, 7.63] & 117 \\
 & SNI02 & 353\,657 & 5.11 & $6.18$ & [3.94, 8.42] & 121 \\
 & SNI07 & 1\,266\,700 & 3.90 & $5.31$ & [3.53, 7.08] & 136 \\
\addlinespace
\multirow{3}{*}{Industry exit} & SNI92 & 622\,823 & 8.11 & $-13.70$ & [-15.77, -11.63] & -169 \\
 & SNI02 & 242\,582 & 6.10 & $-8.87$ & [-10.40, -7.33] & -145 \\
 & SNI07 & 873\,496 & 5.67 & $-11.78$ & [-13.42, -10.14] & -208 \\
\addlinespace
\multirow{3}{*}{Startup formation} & SNI92 & 988\,126 & 0.71 & $1.05$ & [0.82, 1.29] & 148 \\
 & SNI02 & 353\,657 & 0.89 & $1.17$ & [0.54, 1.80] & 131 \\
 & SNI07 & 1\,266\,700 & 0.92 & $1.72$ & [1.14, 2.30] & 187 \\
\bottomrule
\end{tabular}
\end{table}

\begin{table}[H]
\centering
\small
\setlength{\tabcolsep}{4pt}
\caption{Spatial hold-out. Coefficients in percentage points per one-standard-deviation increase in opportunity density, standard errors clustered by municipality and industry in parentheses. Main: the reported representation, main specification (Table~\ref{si:tab:regional-samples}). Main, industry$\times$fold FE: the reported representation with the fixed effects of the hold-out models. Hold-out: density of each municipality from the representation trained without the labour mobility and common ownership of its fold (cross-fitted, first fold assignment), with municipality$\times$year and industry$\times$fold fixed effects. Range: hold-out coefficients across three random fold assignments. All hold-out coefficients have $p<0.01$. Final column: hold-out as a percentage of main.}
\label{si:tab:holdout-spatial}
\begin{tabular}{llccccr}
\toprule
Outcome & Period & Main & \shortstack{Main, industry\\$\times$fold FE} & Hold-out & \shortstack{Range\\(3 assignments)} & \shortstack{\% of\\main} \\
\midrule
\multirow{3}{*}{Industry entry} & SNI92 & $6.04$ (0.81) & $6.01$ (0.75) & $5.42$ (0.76) & [5.24, 5.42] & 90 \\
 & SNI02 & $6.18$ (1.14) & $6.16$ (1.13) & $5.05$ (1.18) & [4.95, 5.05] & 82 \\
 & SNI07 & $5.31$ (0.90) & $5.33$ (0.89) & $4.02$ (0.93) & [4.02, 4.14] & 76 \\
\addlinespace
\multirow{3}{*}{Industry exit} & SNI92 & $-13.70$ (1.05) & $-13.85$ (1.07) & $-13.83$ (1.07) & [-13.83, -13.55] & 101 \\
 & SNI02 & $-8.87$ (0.78) & $-8.97$ (0.79) & $-9.08$ (0.79) & [-9.08, -8.89] & 102 \\
 & SNI07 & $-11.78$ (0.84) & $-11.85$ (0.84) & $-12.07$ (0.85) & [-12.07, -11.79] & 102 \\
\addlinespace
\multirow{3}{*}{Startup formation} & SNI92 & $1.05$ (0.12) & $1.05$ (0.12) & $0.97$ (0.11) & [0.94, 0.97] & 92 \\
 & SNI02 & $1.17$ (0.32) & $1.13$ (0.32) & $1.00$ (0.34) & [0.95, 1.00] & 85 \\
 & SNI07 & $1.72$ (0.30) & $1.72$ (0.29) & $1.40$ (0.30) & [1.40, 1.42] & 82 \\
\bottomrule
\end{tabular}
\end{table}

\begin{table}[H]
\centering
\small
\setlength{\tabcolsep}{4pt}
\caption{Temporal hold-out, SNI07. Coefficients in percentage points per one-standard-deviation increase in opportunity density, standard errors clustered by municipality and industry in parentheses. Hold-out: density from a representation trained only on register data up to year $T_0$; main: the reported representation on the same observations and with the same fixed effects. (A) Density in explanatory year $T_0+1$, outcomes in $T_0+2$ ($T_0=2015$--$2017$); the three explanatory years are estimated jointly, with year-specific coefficients, municipality$\times$year and industry$\times$year fixed effects. (B) Density in $T_0$, entry and exit between $T_0$ and $T_0+h$ (startup formation $h=1$ only); windows $T_0$ with $T_0+h\le2019$ are pooled with municipality$\times$year and industry$\times T_0$ fixed effects. Final column: hold-out as a percentage of main.}
\label{si:tab:holdout-temporal}
\begin{tabular}{llccr}
\toprule
Outcome & & Main & Hold-out & \% of main \\
\midrule
\multicolumn{5}{l}{\textit{A. Explanatory year (representation trained up to the preceding year)}} \\
\multirow{4}{*}{Industry entry} & 2016--2018 & $5.27$ (0.98) & $4.05$ (0.95) & 77 \\
 & 2016 & $4.41$ (1.18) & $2.82$ (1.09) & 64 \\
 & 2017 & $5.59$ (1.08) & $4.48$ (1.05) & 80 \\
 & 2018 & $5.81$ (1.19) & $4.87$ (1.17) & 84 \\
\addlinespace
\multirow{4}{*}{Industry exit} & 2016--2018 & $-11.18$ (0.82) & $-10.84$ (0.82) & 97 \\
 & 2016 & $-11.89$ (1.16) & $-11.20$ (1.13) & 94 \\
 & 2017 & $-10.86$ (0.93) & $-10.63$ (0.94) & 98 \\
 & 2018 & $-10.80$ (0.91) & $-10.69$ (0.92) & 99 \\
\addlinespace
\multirow{4}{*}{Startup formation} & 2016--2018 & $1.81$ (0.37) & $1.37$ (0.35) & 75 \\
 & 2016 & $2.12$ (0.53) & $1.57$ (0.49) & 74 \\
 & 2017 & $1.16$ (0.45) & $0.75$ (0.44) & 65 \\
 & 2018 & $2.15$ (0.52) & $1.77$ (0.50) & 82 \\
\midrule
\multicolumn{5}{l}{\textit{B. Horizon $h$ in years (windows $T_0$)}} \\
\multirow{3}{*}{Industry entry} & 1 (2015--2018) & $5.24$ (0.94) & $4.32$ (0.91) & 82 \\
 & 2 (2015--2017) & $7.51$ (1.35) & $5.89$ (1.30) & 79 \\
 & 3 (2015--2016) & $8.79$ (1.61) & $6.56$ (1.52) & 75 \\
\addlinespace
\multirow{3}{*}{Industry exit} & 1 (2015--2018) & $-10.80$ (0.78) & $-10.52$ (0.78) & 97 \\
 & 2 (2015--2017) & $-15.77$ (1.14) & $-15.32$ (1.14) & 97 \\
 & 3 (2015--2016) & $-19.62$ (1.42) & $-19.13$ (1.42) & 98 \\
\addlinespace
Startup formation & 1 (2015--2018) & $1.74$ (0.34) & $1.43$ (0.33) & 82 \\
\bottomrule
\end{tabular}
\end{table}

\begin{table}[H]
\centering
\small
\setlength{\tabcolsep}{4pt}
\caption{Training stability. Coefficients in percentage points per one-standard-deviation increase in opportunity density, main specification. Main: the reported representation, standard errors clustered by municipality and industry in parentheses. Retrained: the same training repeated without perturbation. Perturbed initializations: mean, standard deviation, and range over ten representations trained from randomly perturbed text initializations.}
\label{si:tab:holdout-seeds}
\begin{tabular}{llccccc}
\toprule
 & & & & \multicolumn{3}{c}{Perturbed initializations ($n=10$)} \\
\cmidrule(lr){5-7}
Outcome & Period & Main & Retrained & Mean & SD & Range \\
\midrule
\multirow{3}{*}{Industry entry} & SNI92 & $6.04$ (0.81) & $6.06$ & $6.04$ & 0.02 & [6.00, 6.08] \\
 & SNI02 & $6.18$ (1.14) & $5.98$ & $6.38$ & 0.13 & [6.09, 6.53] \\
 & SNI07 & $5.31$ (0.90) & $5.31$ & $5.18$ & 0.17 & [4.99, 5.46] \\
\addlinespace
\multirow{3}{*}{Industry exit} & SNI92 & $-13.70$ (1.05) & $-13.73$ & $-13.67$ & 0.05 & [-13.77, -13.61] \\
 & SNI02 & $-8.87$ (0.78) & $-8.90$ & $-8.97$ & 0.06 & [-9.08, -8.89] \\
 & SNI07 & $-11.78$ (0.84) & $-11.79$ & $-11.78$ & 0.10 & [-11.96, -11.62] \\
\addlinespace
\multirow{3}{*}{Startup formation} & SNI92 & $1.05$ (0.12) & $1.06$ & $1.05$ & $<0.01$ & [1.04, 1.06] \\
 & SNI02 & $1.17$ (0.32) & $1.15$ & $1.22$ & 0.04 & [1.12, 1.25] \\
 & SNI07 & $1.72$ (0.30) & $1.72$ & $1.68$ & 0.04 & [1.63, 1.74] \\
\bottomrule
\end{tabular}
\end{table}

\clearpage
\begin{table}[H]
\centering
\scriptsize
\setlength{\tabcolsep}{4pt}
\caption{Multiple regressions of industry entry, industry exit, and startup formation on opportunity density and one relational-source density or the untrained text initialization. Each row is one linear probability model, estimated per classification period, with both densities standardized within the period and municipality$\times$year and industry fixed effects. Standard errors are clustered by municipality and industry. Coefficients are percentage points per standard deviation of each density, with pointwise 95\% confidence intervals in brackets. Labour mobility and common ownership use the row-normalized relations used in training; input--output relations are unavailable for SNI92. The text comparator uses the untrained 64-dimensional PCA initialization.}
\label{si:tab:multiple_regression}
\begin{tabular}{lllcc}
\toprule
Outcome & Period & Relational source & Opportunity density & Comparator density \\
\midrule
Industry entry & SNI92 & Labour mobility & $2.59$ [0.97, 4.22] & $2.37$ [2.00, 2.74] \\
 &  & Common ownership & $4.12$ [2.67, 5.57] & $1.41$ [1.09, 1.73] \\
 &  & Industry hierarchy & $5.22$ [3.62, 6.82] & $0.65$ [0.14, 1.17] \\
 &  & Text initialization & $5.28$ [3.70, 6.86] & $0.36$ [-0.16, 0.87] \\
\addlinespace[2pt]
 & SNI02 & Labour mobility & $1.85$ [0.38, 3.31] & $2.02$ [1.55, 2.49] \\
 &  & Common ownership & $3.44$ [1.95, 4.94] & $0.56$ [0.31, 0.82] \\
 &  & Input--output relations & $3.97$ [2.45, 5.49] & $0.15$ [-0.88, 1.18] \\
 &  & Industry hierarchy & $3.04$ [1.61, 4.48] & $0.93$ [0.39, 1.46] \\
 &  & Text initialization & $4.35$ [2.77, 5.93] & $-0.24$ [-0.86, 0.37] \\
\addlinespace[2pt]
 & SNI07 & Labour mobility & $1.66$ [-0.29, 3.61] & $1.89$ [1.56, 2.22] \\
 &  & Common ownership & $4.68$ [2.77, 6.58] & $0.49$ [0.33, 0.65] \\
 &  & Input--output relations & $5.73$ [3.81, 7.65] & $-0.15$ [-0.63, 0.32] \\
 &  & Industry hierarchy & $3.21$ [1.28, 5.13] & $1.10$ [0.74, 1.45] \\
 &  & Text initialization & $5.36$ [3.19, 7.52] & $0.13$ [-0.47, 0.73] \\
\midrule
Industry exit & SNI92 & Labour mobility & $-7.30$ [-9.02, -5.58] & $-2.19$ [-2.66, -1.72] \\
 &  & Common ownership & $-9.64$ [-11.43, -7.85] & $-1.28$ [-1.84, -0.72] \\
 &  & Industry hierarchy & $-10.35$ [-12.45, -8.25] & $-0.87$ [-1.68, -0.06] \\
 &  & Text initialization & $-11.07$ [-13.68, -8.45] & $-0.17$ [-0.95, 0.60] \\
\addlinespace[2pt]
 & SNI02 & Labour mobility & $-4.74$ [-5.81, -3.68] & $-1.35$ [-1.88, -0.81] \\
 &  & Common ownership & $-6.20$ [-7.37, -5.03] & $0.11$ [-0.28, 0.51] \\
 &  & Input--output relations & $-6.13$ [-7.21, -5.06] & $0.17$ [-1.14, 1.48] \\
 &  & Industry hierarchy & $-5.06$ [-6.30, -3.81] & $-1.23$ [-1.88, -0.57] \\
 &  & Text initialization & $-5.33$ [-6.87, -3.78] & $-0.64$ [-1.36, 0.08] \\
\addlinespace[2pt]
 & SNI07 & Labour mobility & $-7.64$ [-9.23, -6.06] & $-1.66$ [-2.04, -1.27] \\
 &  & Common ownership & $-10.43$ [-12.09, -8.78] & $-0.25$ [-0.56, 0.05] \\
 &  & Input--output relations & $-10.73$ [-12.28, -9.19] & $-0.21$ [-1.06, 0.63] \\
 &  & Industry hierarchy & $-9.73$ [-11.48, -7.99] & $-0.91$ [-1.49, -0.34] \\
 &  & Text initialization & $-10.88$ [-13.11, -8.65] & $0.04$ [-0.76, 0.84] \\
\midrule
Startup formation & SNI92 & Labour mobility & $0.63$ [0.41, 0.84] & $0.28$ [0.20, 0.36] \\
 &  & Common ownership & $0.74$ [0.53, 0.94] & $0.23$ [0.17, 0.29] \\
 &  & Industry hierarchy & $0.93$ [0.72, 1.15] & $0.08$ [-0.02, 0.19] \\
 &  & Text initialization & $0.98$ [0.74, 1.23] & $0.01$ [-0.10, 0.11] \\
\addlinespace[2pt]
 & SNI02 & Labour mobility & $0.54$ [0.13, 0.95] & $0.21$ [0.12, 0.29] \\
 &  & Common ownership & $0.73$ [0.31, 1.16] & $0.03$ [-0.04, 0.10] \\
 &  & Input--output relations & $0.70$ [0.27, 1.13] & $0.18$ [-0.09, 0.45] \\
 &  & Industry hierarchy & $0.48$ [0.07, 0.89] & $0.27$ [0.10, 0.43] \\
 &  & Text initialization & $0.86$ [0.42, 1.30] & $-0.07$ [-0.24, 0.09] \\
\addlinespace[2pt]
 & SNI07 & Labour mobility & $1.01$ [0.39, 1.62] & $0.39$ [0.29, 0.49] \\
 &  & Common ownership & $1.67$ [1.04, 2.30] & $0.08$ [0.03, 0.13] \\
 &  & Input--output relations & $1.74$ [1.13, 2.36] & $0.09$ [-0.04, 0.22] \\
 &  & Industry hierarchy & $1.06$ [0.46, 1.67] & $0.34$ [0.23, 0.46] \\
 &  & Text initialization & $1.69$ [0.99, 2.40] & $0.06$ [-0.12, 0.24] \\
\bottomrule
\end{tabular}
\end{table}

\clearpage
\begin{table}[H]
\centering
\footnotesize
\setlength{\tabcolsep}{4pt}
\caption{Opportunity-density associations under alternative fixed-effects specifications. Each cell reports a coefficient in percentage points per standard deviation of $D^{\mathrm{A,log}}$, pooled across periods within each outcome, from a linear probability model with opportunity density as the sole density regressor; 95\% confidence intervals are in brackets. Fixed effects are absorbed by alternating projections; standard errors are clustered by municipality and industry, and intervals use a $t$ distribution with $\min(G_{\mathrm{municipality}},G_{\mathrm{industry}})-1$ degrees of freedom. Column 1 is the main specification. The final row sums sample sizes over the nine models in each column; observations can appear in more than one outcome model. These are single-density robustness models, not the multiple regressions in Table~\ref{si:tab:multiple_regression}.}
\label{si:tab:fe_robustness}
\begin{tabular}{llccc}
\toprule
 & & (1) & (2) & (3) \\
Outcome & Period & \shortstack{Municipality$\times$year\\+ industry} & \shortstack{Municipality + year\\+ industry} & \shortstack{Municipality$\times$industry\\+ year} \\
\midrule
\multirow{3}{*}{Industry entry} & SNI92 & $\mathbf{6.04}$ [4.44, 7.63] & $4.50$ [2.17, 6.84] & $2.51$ [0.85, 4.17] \\
 & SNI02 & $\mathbf{6.18}$ [3.94, 8.42] & $6.14$ [3.90, 8.38] & $-2.72$ [-9.33, 3.89] \\
 & SNI07 & $\mathbf{5.31}$ [3.53, 7.08] & $5.32$ [3.54, 7.09] & $6.44$ [3.49, 9.39] \\
\addlinespace
\multirow{3}{*}{Industry exit} & SNI92 & $\mathbf{-13.70}$ [-15.77, -11.63] & $-13.58$ [-15.62, -11.54] & $-3.74$ [-6.70, -0.78] \\
 & SNI02 & $\mathbf{-8.87}$ [-10.40, -7.33] & $-8.92$ [-10.46, -7.39] & $-3.96$ [-9.09, 1.16] \\
 & SNI07 & $\mathbf{-11.78}$ [-13.42, -10.14] & $-11.71$ [-13.35, -10.08] & $-8.94$ [-11.56, -6.31] \\
\addlinespace
\multirow{3}{*}{Startup formation} & SNI92 & $\mathbf{1.05}$ [0.82, 1.29] & $0.87$ [0.59, 1.15] & $0.52$ [0.27, 0.77] \\
 & SNI02 & $\mathbf{1.17}$ [0.54, 1.80] & $1.16$ [0.53, 1.79] & $-0.88$ [-2.92, 1.16] \\
 & SNI07 & $\mathbf{1.72}$ [1.14, 2.30] & $1.73$ [1.14, 2.31] & $3.33$ [2.20, 4.45] \\
\midrule
\multicolumn{2}{l}{Observations (sum over models)} & 6\,955\,867 & 6\,955\,867 & 6\,905\,186 \\
\bottomrule
\end{tabular}
\end{table}

\clearpage
\begin{table}[H]
\centering
\scriptsize
\setlength{\tabcolsep}{4pt}
\caption{Multiple regressions of positive employment and wage growth on opportunity density and one relational-source density or the untrained text initialization. Each row is one linear probability model, estimated per classification period, with both densities standardized within the period and municipality$\times$year and industry fixed effects. Standard errors are clustered by municipality and industry. Coefficients are percentage points per standard deviation of each density, with pointwise 95\% confidence intervals in brackets. Labour mobility and common ownership use the row-normalized relations used in training; input--output relations are unavailable for SNI92. The text comparator uses the untrained 64-dimensional PCA initialization.}
\label{si:tab:multiple_regression_growth}
\begin{tabular}{lllcc}
\toprule
Outcome & Period & Relational source & Opportunity density & Comparator density \\
\midrule
\shortstack[l]{Positive employment\\growth} & SNI92 & Labour mobility & $-0.20$ [-1.71, 1.31] & $2.49$ [2.07, 2.91] \\
 &  & Common ownership & $2.48$ [0.94, 4.02] & $1.41$ [0.82, 1.99] \\
 &  & Industry hierarchy & $4.00$ [2.43, 5.57] & $0.32$ [-0.39, 1.02] \\
 &  & Text initialization & $5.31$ [3.45, 7.17] & $-0.52$ [-1.18, 0.15] \\
\addlinespace[2pt]
 & SNI02 & Labour mobility & $-0.04$ [-1.50, 1.42] & $2.43$ [1.58, 3.29] \\
 &  & Common ownership & $1.53$ [0.03, 3.03] & $0.97$ [0.02, 1.91] \\
 &  & Input--output relations & $2.71$ [1.27, 4.15] & $-1.31$ [-3.23, 0.62] \\
 &  & Industry hierarchy & $2.11$ [0.67, 3.55] & $0.36$ [-0.61, 1.33] \\
 &  & Text initialization & $2.45$ [0.60, 4.29] & $-0.02$ [-1.09, 1.05] \\
\addlinespace[2pt]
 & SNI07 & Labour mobility & $1.59$ [-0.10, 3.28] & $3.09$ [2.62, 3.55] \\
 &  & Common ownership & $6.13$ [4.34, 7.92] & $0.92$ [0.52, 1.31] \\
 &  & Input--output relations & $7.06$ [5.36, 8.77] & $1.14$ [-0.03, 2.32] \\
 &  & Industry hierarchy & $5.94$ [4.13, 7.76] & $1.33$ [0.61, 2.05] \\
 &  & Text initialization & $7.85$ [5.70, 9.99] & $-0.21$ [-1.11, 0.68] \\
\midrule
Positive wage growth & SNI92 & Labour mobility & $0.18$ [-1.59, 1.96] & $1.78$ [1.24, 2.32] \\
 &  & Common ownership & $2.70$ [0.94, 4.46] & $0.42$ [-0.21, 1.06] \\
 &  & Industry hierarchy & $3.58$ [1.52, 5.64] & $-0.30$ [-1.44, 0.84] \\
 &  & Text initialization & $4.38$ [1.88, 6.87] & $-0.62$ [-1.56, 0.33] \\
\addlinespace[2pt]
 & SNI02 & Labour mobility & $0.12$ [-1.32, 1.56] & $1.86$ [1.09, 2.62] \\
 &  & Common ownership & $1.66$ [0.19, 3.13] & $0.33$ [-0.47, 1.12] \\
 &  & Input--output relations & $2.56$ [1.02, 4.11] & $-2.51$ [-4.61, -0.41] \\
 &  & Industry hierarchy & $1.78$ [0.08, 3.48] & $0.24$ [-1.12, 1.61] \\
 &  & Text initialization & $1.81$ [-0.20, 3.83] & $0.13$ [-0.99, 1.25] \\
\addlinespace[2pt]
 & SNI07 & Labour mobility & $-2.15$ [-4.19, -0.11] & $2.52$ [1.89, 3.14] \\
 &  & Common ownership & $1.62$ [-0.20, 3.44] & $0.38$ [-0.21, 0.98] \\
 &  & Input--output relations & $1.80$ [-0.14, 3.73] & $0.94$ [-0.10, 1.98] \\
 &  & Industry hierarchy & $1.86$ [-0.27, 4.00] & $0.33$ [-0.90, 1.56] \\
 &  & Text initialization & $3.33$ [0.92, 5.74] & $-0.90$ [-2.09, 0.30] \\
\bottomrule
\end{tabular}
\end{table}

\clearpage
\begin{figure}[H]
\centering
\includegraphics[width=\textwidth]{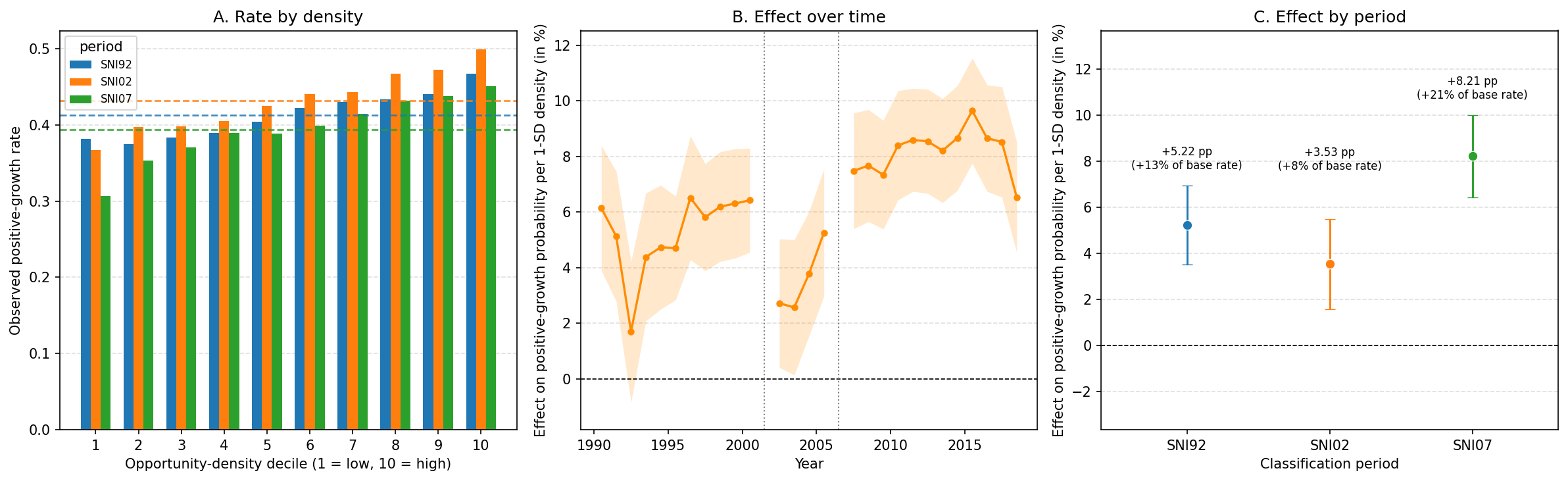}
\caption{\textbf{Opportunity density and positive employment growth.} The outcome equals one when industry employment increases between $t$ and $t+1$, among industries with positive employment in at least one of those years. Panel A shows observed probabilities by within-period opportunity-density decile; horizontal dashed lines show baseline rates. Panels B and C show year-specific and classification-period coefficients with 95\% confidence intervals, in percentage points per one-standard-deviation increase in the main opportunity density $D^{\mathrm{A,log}}$, using the standard deviation pooled across periods. Models include municipality$\times$year and industry fixed effects; year-specific coefficients come from density$\times$base-year interactions in the same model; standard errors are clustered by municipality and industry. Dotted vertical lines mark classification changes. Period sample sizes are 673,826, 260,664, and 922,960 for SNI92, SNI02, and SNI07. Any ``Effect'' or ``in \%'' labels in the supplied plot refer to associations in percentage points.}
\label{si:fig:si-growth-density}
\end{figure}

\begin{figure}[H]
\centering
\includegraphics[width=\textwidth]{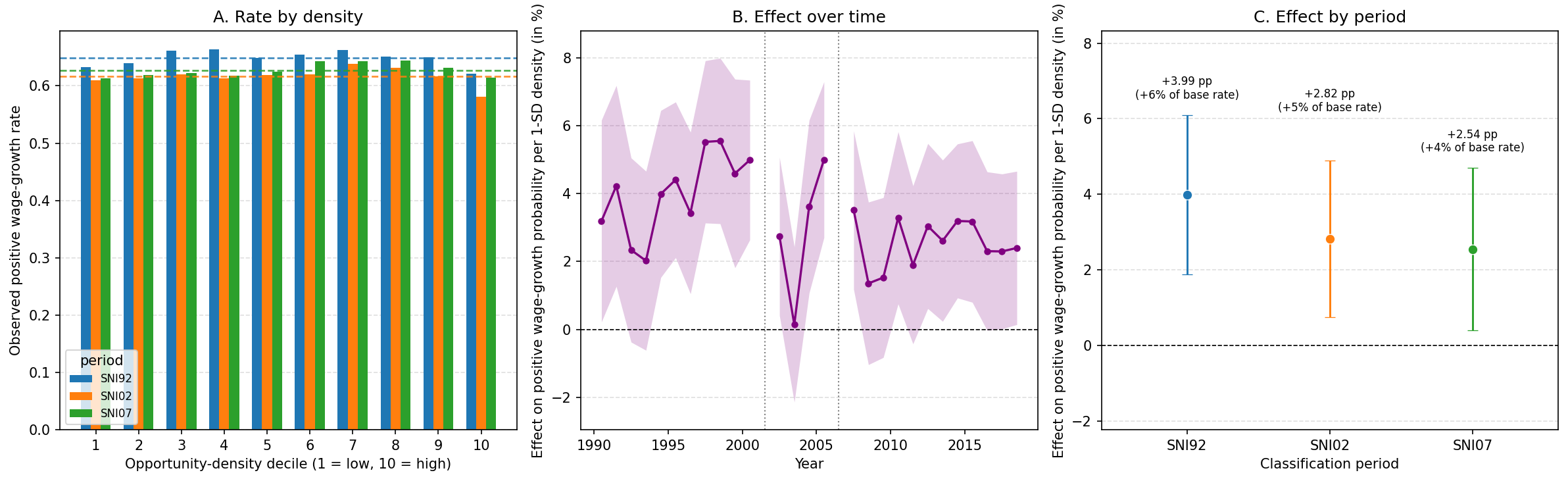}
\caption{\textbf{Opportunity density and positive wage growth.} The outcome equals one when mean annual labour income rises between $t$ and $t+1$, among cells with more than five workers in both years. Panel A shows observed probabilities by within-period opportunity-density decile; horizontal dashed lines show baseline rates. Panels B and C show year-specific and classification-period coefficients with 95\% confidence intervals, in percentage points per one-standard-deviation increase in the main opportunity density $D^{\mathrm{A,log}}$, using the standard deviation pooled across periods. Models include municipality$\times$year and industry fixed effects; year-specific coefficients come from density$\times$base-year interactions in the same model; standard errors are clustered by municipality and industry. Dotted vertical lines mark classification changes. Period sample sizes are 366,937, 143,571, and 501,061 for SNI92, SNI02, and SNI07. Any ``Effect'' or ``in \%'' labels in the supplied plot refer to associations in percentage points.}
\label{si:fig:si-wage-growth}
\end{figure}

\clearpage
\begin{figure}[H]
\centering
\includegraphics[width=\textwidth]{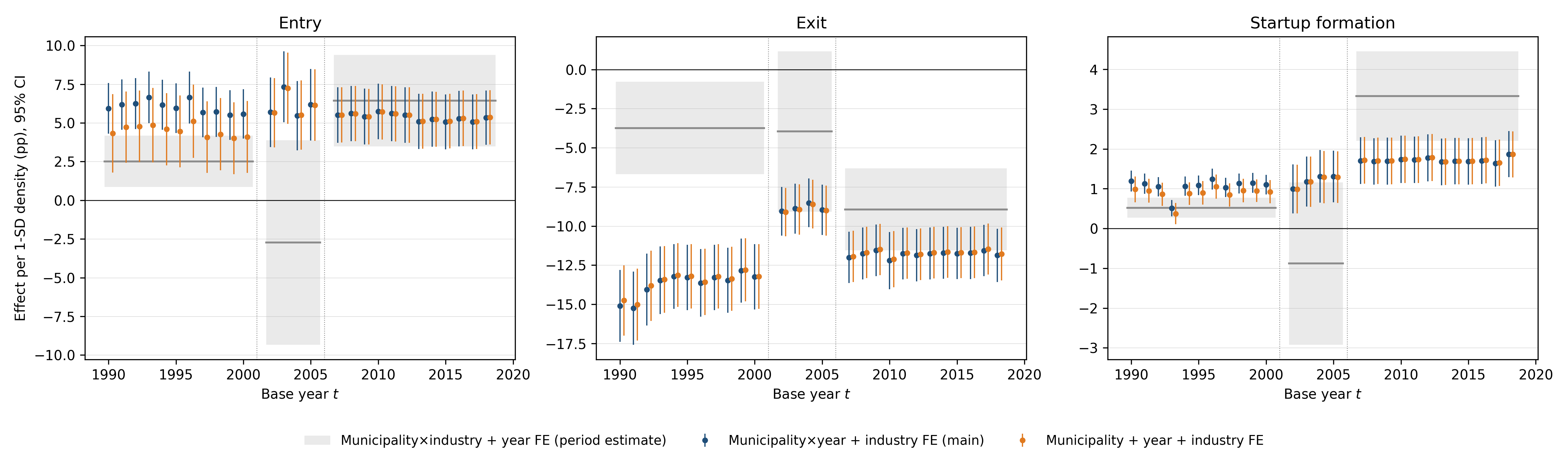}
\caption{\textbf{Opportunity-density associations under alternative fixed-effects specifications.} Year-specific coefficients in percentage points per one-standard-deviation increase in opportunity density, with 95\% confidence intervals, under the main specification (municipality$\times$year and industry fixed effects) and with additive municipality, year, and industry fixed effects. Grey bands show the period estimate and its 95\% confidence interval with municipality$\times$industry and year fixed effects. Density uses the standard deviation pooled across periods within each outcome. Standard errors are clustered by municipality and industry. Dotted lines separate the SNI92, SNI02, and SNI07 periods. These are single-density models; ``Start-up entry'' in the supplied plot denotes startup formation, and ``Effect'' denotes an association.}
\label{si:fig:fe_robustness_annual}
\end{figure}

\begin{figure}[H]
\centering
\includegraphics[width=\textwidth]{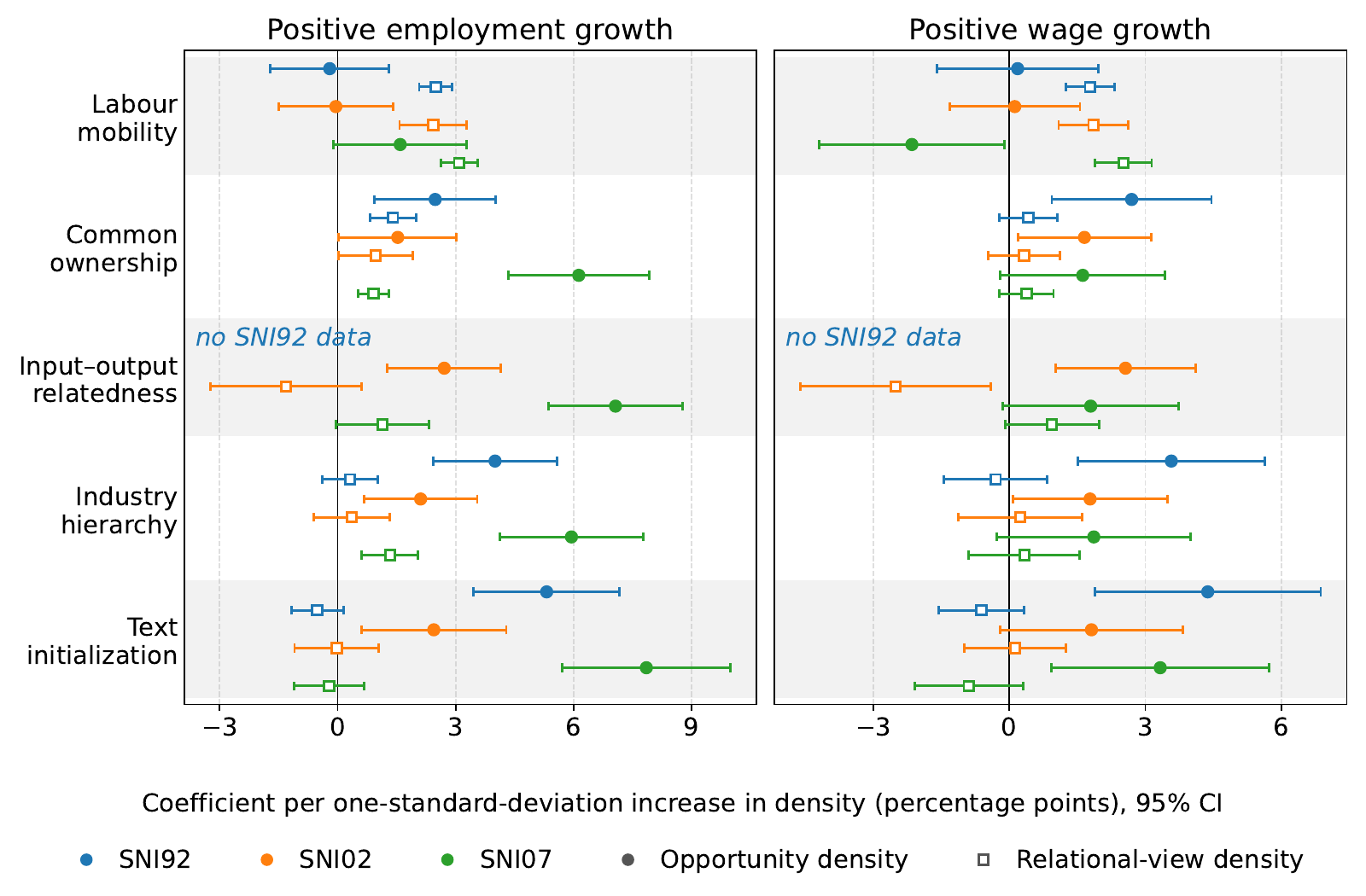}
\caption{\textbf{Opportunity density and relational-source densities in multiple regressions: employment and wage growth.} As Fig.~\ref{fig:multiple-regression} in the main text, for the probability of positive employment growth and positive wage growth. Each row and period shows one linear probability model with opportunity density (filled circles) and the density derived from one relational source or the untrained text initialization (open squares), with municipality$\times$year and industry fixed effects. Coefficients are percentage points per standard deviation of each density, standardized within the classification period; bars show 95\% confidence intervals with standard errors clustered by municipality and industry. Colours mark classification periods. Estimates are reported in Table~\ref{si:tab:multiple_regression_growth}; input--output relations are not available for SNI92.}
\label{si:fig:multiple-regression-growth}
\end{figure}

\clearpage
\section{Supporting Methods}
\label{si:sec:methods}

We learn one shared latent representation from several relational sources of industries. Each entity is an industry code in a particular classification version. Economic views describe labour mobility, common ownership, and input--output relations. Industry hierarchy and classification concordances provide additional constraints. All targets use the same cosine geometry, without source-specific projections of the embeddings.

Each relational source is encoded as a non-negative weighted graph on its relevant industry nodes. Row normalization gives a transition matrix, and graph diffusion produces scale-specific relational targets. Following semantic initialization, the shared industry embeddings are optimized against these targets and the ordinal hierarchy constraint. We assess reconstruction and classification fidelity, then combine latent proximity with regional employment portfolios to calculate opportunity density. Regional outcomes assess the empirical relevance of this proposed industrial-structural measure.

\subsection{Industry codes}
\label{si:subsec:industry-codes}

All relations are defined on Swedish Standard Industrial Classification (SNI) codes. We use SNI~1992 (SNI92), SNI~2002 (SNI02), and SNI~2007 (SNI07). Codes remain version-specific, so an identical digit string in two versions denotes two different entities. Each four-digit industry belongs to a three-digit group, a two-digit division, and a lettered section. The model contains 2,614 nodes: 1,634 four-digit industries and 980 hierarchy hubs. The four-digit counts are 505, 514, and 615 in SNI92, SNI02, and SNI07. Hub counts are 717 three-digit groups (222, 223, and 272), 208 divisions (60, 60, and 88), and 55 sections (17, 17, and 21).

Each code is a node in the graphs described below. Four-digit industries have independently learned embeddings; hubs are represented by their descendant means (Section~\ref{si:subsec:text-initialization}). Classification concordances link corresponding activities across adjacent versions while preserving version-specific entities.

\subsubsection{Labour mobility}
Labour mobility is measured using year-to-year transitions in linked employer–employee register data, following established approaches that identify industry changes from longitudinal worker records and exclude workers who remain in the same industry \cite{peterfrykblomMetodOchData2021,mondaniEvolvingNetworkLabor2017}. A move is counted only when both years fall inside the same classification period: 1990--2001 for SNI92, 2002--2006 for SNI02 and 2007--2019 for SNI07. Year pairs that straddle a change of classification are dropped, so that recoding is never read as an economic move, and workers who stay in the same four-digit industry are not
counted.

Within each period we first ask how many moves a pair of industries would be
expected to exchange given their size, growth and pay. Expected directed flows
are fitted by Poisson regression over all ordered pairs of industries,
including pairs with no observed move,
\begin{equation}
\begin{aligned}
\log \operatorname{E}[f_{ij}]
={}& \beta_0
+\beta_1 \log(1+e_i)
+\beta_2 \log(1+e_j) \\
&+\beta_3 g_i
+\beta_4 g_j \\
&+\beta_5 \log(1+y_i)
+\beta_6 \log(1+y_j).
\end{aligned}
\label{si:eq:expected-worker-flow}
\end{equation}
where $e$, $g$ and $y$ are an industry's mean employment (headcount), mean annual
employment growth (truncated to $[-0.9,3]$) and mean employment income over the period.
All coefficients are estimated without sign restrictions. Observed moves $f_{ij}$ are
then compared with expected moves, and the two directions are averaged,
\begin{equation}
r_{ij}=\frac{f_{ij}+1}{\widehat{\operatorname{E}}[f_{ij}]+1},
\qquad
\phi^{\mathrm{lab}}_{ij}=\tfrac{1}{2}\left(r_{ij}+r_{ji}\right).
\label{si:eq:labour-relatedness}
\end{equation}
The added ones keep the ratio finite for rare pairs. The directional-to-symmetric construction is consistent with prior labour-relatedness measures that first estimate $i\rightarrow j$ and $j\rightarrow i$ separately and then average the two normalized values \cite{elekesRegionalResilienceNetwork2024}

The use of observed flows relative to flows expected from industry characteristics follows the skill-relatedness literature, especially Neffke and Henning \cite{neffkeSkillRelatednessFirm2013}, who estimate expected directed labour flows using origin- and destination-industry size, growth, and wage characteristics

A pair is kept when the two directions together contain at least ten moves in the period. Because labour-flow matrices are sparse and relationships involving small industries are less precisely measured, prior studies impose minimum-flow thresholds or remove weak links before constructing the final network \cite{ocleryModularStructureLabour2022}.

\subsubsection{Common-ownership relations}
\label{si:subsubsec:common-ownership}

Common ownership is also measured between four-digit industries. For every
enterprise and year we list the distinct industries in which that enterprise
employs someone and count each pair of those industries once, regardless of how
many employees stand behind it. Enterprise-years covering more than 30
distinct industries are dropped before pairs are formed, since these are
typically umbrella identifiers that would otherwise link hundreds of unrelated
industries. Counts $c_{ij}$ are pooled over years within a classification
period and never across periods, and a pair is kept when it occurs in at least
three enterprise-years. The count is normalized by how often the two
industries co-occur with anything at all,
\begin{equation}
\phi^{\mathrm{own}}_{ij}=
\frac{c_{ij}+c_{ji}}
{c_{i\cdot}+c_{\cdot j}+c_{j\cdot}+c_{\cdot i}},
\label{si:eq:ownership-relatedness}
\end{equation}
where a dot denotes the sum over the corresponding row or column. Industries
that appear in many enterprises are therefore not treated as related to
everything.

\subsubsection{Input--output relations}
\label{si:subsubsec:input-output-relations}

Input--output relations are measured at the two-digit industry level, which corresponds to the effective resolution of the available symmetric input--output tables. We use three sources. For SNI07, we use Statistics Sweden's symmetric input--output tables for 2008--2016 and Sweden's observations in Eurostat's symmetric input--output dataset for 2010--2019. The Eurostat data are restricted to Sweden, domestic transactions, national-currency values, and product-to-product observations. For the pre-2008 period, we use Sweden's block from the 2013 release of the World Input--Output Database (WIOD) for 1995, 2000, and 2005. The WIOD release covers 1995--2011 and uses NACE Rev.1.1-style industries; in this project these observations are treated as SNI02-compatible. The source tables and their classifications are documented by Statistics Sweden, Eurostat, and WIOD \citep{statisticsswedenInputOutputTables2019,eurostat_suiot,timmerIllustratedUserGuide2015}.
The sources are retained in their native classification systems. SCB and Eurostat product codes are translated to SNI07 two-digit divisions, while WIOD industry codes are translated to SNI02 two-digit divisions. Aggregated source codes are expanded to the divisions they cover; for example, a code covering divisions 10--12 is mapped to 10, 11, and 12. When a source cell covers several origin and destination divisions, its value is divided equally across the resulting division pairs so that the total value is conserved. The implementation records the source-code translation and its audit table. No SNI92 input--output source is currently available, and WIOD observations are not crosswalked into SNI07 before relatedness is calculated.
For each source separately, flows are pooled across the listed years and converted into a symmetric flow-strength measure. Let \(f_{ij}\) denote the flow from division \(i\) to division \(j\), \(f_{i\cdot}\) its total outflow, and \(f_{\cdot i}\) its total inflow. We define
\begin{equation}
\phi^{\mathrm{io}}_{ij}=
\frac{f_{ij}+f_{ji}}
{f_{i\cdot}+f_{\cdot i}+f_{j\cdot}+f_{\cdot j}} .
\label{si:eq:io-relatedness}
\end{equation}
For pairs observed in both the SCB and Eurostat SNI07 tables, the source-specific values are averaged. The resulting input--output relations are stored separately as an SNI07 table, combining SCB and Eurostat, and an SNI02 table, based on WIOD. They are applied to two-digit SNI hub nodes in the graph; the procedure does not create direct four-digit input--output edges. The resulting two-digit input--output targets can nevertheless influence the four-digit embedding through the model's hub-aggregation step.

\subsubsection{Industry hierarchy}
The classification itself is a relation: within each classification version every four-digit
industry belongs to a three-digit group, every group to a two-digit division
and every division to a section. Each code is linked to its parent with weight
one, and the link is read in both directions. Hierarchy links never cross
classification versions. After the row normalization of
Equation~\eqref{si:eq:row-normalization}, a four-digit industry sends all of its
weight to its single parent, an intermediate code splits its weight evenly
between its children and its own parent, and a section splits its weight evenly
among its divisions.

\subsubsection{Classification concordances}
\label{si:subsubsec:cross-period-concordances}

Official concordances link four-digit codes of consecutive classifications, one
from SNI92 to SNI02 and one from SNI02 to SNI07. The two are built separately
and each is read in both directions. A code distributes a total weight of one
evenly over the codes it is mapped to: if code $i$ has $n_i$ listed
counterparts, each of those links receives weight $1/n_i$, and the same is done
from the newer code back to the older one. One-to-many and many-to-one
correspondences are thereby preserved, while a code with many counterparts does
not contribute more weight than a code with a single counterpart.

\subsubsection{Transition matrices and training targets}
\label{si:subsec:diffusion-targets}

Each empirical source defines a relation layer, indexed by $\ell$. The relation
may describe labour mobility, common ownership, input--output structure,
correspondence between two classification periods, or the industry hierarchy.
A layer is defined on a domain $D_\ell$, consisting of the industry codes to
which that source applies. Some layers generate multiple training targets when
they are evaluated at different diffusion depths.

For each relation layer $\ell$, let $W^{(\ell)}$ denote its non-negative
weighted adjacency matrix on domain $D_\ell$. Self-links are removed. We convert
this matrix into a row-normalized transition matrix,
\begin{equation}
P^{(\ell)}_{ij}
=
\frac{W^{(\ell)}_{ij}}
{\sum_{k\in D_\ell} W^{(\ell)}_{ik}},
\label{si:eq:row-normalization}
\end{equation}
for rows with positive outgoing weight. Thus, every non-zero row sums to one.
Rows without outgoing links remain zero and are excluded from the loss.

A training target is obtained by following the transitions in one relation
layer for $t$ steps:
\begin{equation}
P^{(\ell,t)}
=
\left(P^{(\ell)}\right)^t.
\label{si:eq:layer-diffusion}
\end{equation}
Here, $t=1$ represents direct relatedness, whereas larger values incorporate
paths through intermediate industries. Diffusion is performed separately
within each relation layer. When a layer is represented at multiple diffusion
depths, the resulting targets are retained separately rather than averaged.

The model uses seventeen training targets. Labour mobility
and the hierarchy are represented at $t=1$, $t=2$, and $t=4$, so that the
embedding captures both direct links and broader local connectivity. Worker
mobility contributes three scales for each of SNI92, SNI02, and SNI07. The
hierarchy contributes the same three scales across its classification levels.
The $t=1$ hierarchy target is replaced by an ordinal target defined only on
the SNI07 four-digit domain. The $t=2$ and $t=4$ hierarchy targets remain
categorical diffusion targets over the hub-inclusive hierarchy domain.

Common ownership is represented at $t=1$ and $t=4$ on the combined
block-diagonal graph of four-digit industries from all three classification
periods. The direct scale is the natural comparison for pairwise ownership,
while the additional $t=4$ target incorporates indirect ownership connections. The
input--output layer uses only $t=1$ at the two-digit level, matching the native
resolution of those tables. The SNI92--SNI02 and SNI02--SNI07 concordances also
use only $t=1$, because they encode direct one-to-one or one-to-many
classification transitions. Industry descriptions enter only through the semantic
initialization (Section~\ref{si:subsec:text-initialization}) and define no training target.

For the ordinal target, other industries are divided into four groups:
industries in the same three-digit group; industries in the same two-digit
division but a different three-digit group; industries in the same section but
a different two-digit division; and industries in a different section. For
each focal industry $i$, the objective encourages progressively lower
mean temperature-scaled cosine scores to these groups:
\begin{equation}
\overline{a}_{i,\mathrm{3d}}
>
\overline{a}_{i,\mathrm{2d}}
>
\overline{a}_{i,\mathrm{section}}
>
\overline{a}_{i,\mathrm{other}}.
\label{si:eq:hierarchy-order}
\end{equation}
A margin-ranking loss penalizes violations between neighboring groups, using a
margin of $0.05$.
For each row and each adjacent tier pair present in that row, the penalty is
$[0.05+\overline a_{i,\mathrm{farther}}-\overline a_{i,\mathrm{closer}}]_+$.
Penalties are averaged over valid adjacent tier pairs within a row, then over active rows.
The constraint acts on tier means, not on every individual industry pair, and uses no softmax.

\subsection{Learning the shared latent representation}
\label{si:subsec:learning-opportunity-space}

All relation layers are learned in a single shared latent space. We store one
64-dimensional vector for each of the $2,614$ nodes in the latent matrix
\begin{equation}
Z\in\mathbb{R}^{2614\times64},
\end{equation}
where $z_i$ denotes the row associated with node $i$. The rows corresponding to
four-digit industries are the model's free parameters. Higher-level nodes are
represented deterministically from these four-digit vectors before they are
used by any relation layer.

\subsubsection{Text-informed initialization and hierarchy aggregation}
\label{si:subsec:text-initialization}

Each node's official industry description is encoded once using the frozen
\texttt{sentence-\allowbreak transformers/\allowbreak all-\allowbreak MiniLM-\allowbreak L6-\allowbreak v2} model. The resulting
384-dimensional description embeddings are reduced to 64 dimensions using
principal-components analysis fitted on the descriptions of all $2,614$ nodes.
The reduced vectors are normalized to unit length and used to initialize the
rows of $Z$.

The language model remains frozen throughout relational training and does not
define a separate training objective. After initialization, only the rows of
$Z$ corresponding to four-digit industries are updated by the objectives
associated with the relation layers. The higher-level rows are not learned
independently. Instead, their effective representations are constructed from
their four-digit descendants at every forward pass.

For a higher-level node $a$, let $\mathcal{D}(a)$ denote the set of its
four-digit descendants in the same classification version. Its effective
representation is defined as the flat mean
\begin{equation}
\widetilde{z}_a
=
\frac{1}{|\mathcal{D}(a)|}
\sum_{i\in\mathcal{D}(a)} z_i,
\label{si:eq:hub-aggregation}
\end{equation}
whereas
\begin{equation}
\widetilde{z}_i=z_i
\end{equation}
for a four-digit industry $i$. The relation layers therefore operate on the
effective representations $\widetilde{z}$, while the independently learned
quantities are the four-digit vectors $z_i$.

Aggregation is performed directly over four-digit descendants rather than
recursively over intermediate hierarchy levels. Consequently, each four-digit
industry contributes equal weight to the representation of its three-digit
group, two-digit division, or section. Because higher-level representations are
functions of their descendants, gradients associated with a higher-level node
propagate to the four-digit vectors that define it.

\subsubsection{Shared-cosine observation model}
\label{si:subsec:shared-cosine}
We index individual training targets by $q$. Each target is associated with a
relation layer $\ell(q)$, a domain $D_q$, and, for categorical diffusion
targets, a transition depth $t_q$.
The latent similarity matrix has entries $S_{ij}(Z)=\cos(\widetilde z_i,\widetilde z_j)$. For each training target $q$, defined on domain $D_q$, the model assigns a
score to every pair of distinct nodes using the same shared latent
representation:
\begin{equation}
a^{(q)}_{ij}
=
\frac{\cos\left(\widetilde{z}_i,\widetilde{z}_j\right)}
{\tau_q},
\qquad
i,j\in D_q,\quad i\neq j.
\label{si:eq:cosine-score}
\end{equation}
The diagonal is masked so that a node cannot contribute to its own predicted
relatedness distribution. Each target has one learned positive temperature.
Let $\eta_q$ denote its unconstrained scalar parameter. The temperature is
defined as
\begin{equation}
\tau_q
=
\exp\left[
\operatorname{clip}(\eta_q,-1,1)
\right].
\label{si:eq:temperature}
\end{equation}
The model therefore uses no target-specific matrix, projection, or neural
scoring head. Target-specific differences enter only through the domain,
empirical target, loss, and temperature.

For categorical targets, the latent similarity distribution is obtained by applying a softmax over the
off-diagonal nodes in the target domain:
\begin{equation}
Q^{(q)}_{ij}
=
\frac{\exp\left(a^{(q)}_{ij}\right)}
{\displaystyle\sum_{k\in D_q\setminus\{i\}}
\exp\left(a^{(q)}_{ik}\right)},
\qquad
j\in D_q\setminus\{i\}.
\label{si:eq:predicted-distribution}
\end{equation}

For categorical targets, the diagonal of the empirical target is also removed.
Each target row is then renormalized over the same off-diagonal support used by
the prediction. Rows with no remaining target mass are excluded from the loss.

Labour-mobility, common-ownership, and input--output targets minimize the
row-wise Kullback--Leibler divergence,
\begin{equation}
\operatorname{KL}
\left(
P^{(q)}_i \,\middle\|\, Q^{(q)}_i
\right),
\end{equation}
averaged over active rows. The categorical hierarchy-diffusion and concordance
targets use cross-entropy. For a fixed target, raw KL and cross-entropy have identical gradients because target entropy is constant. Their numerical loss values differ, however, and affect baseline normalization, saturation, and dynamic reweighting. The ordinal hierarchy target instead uses the
margin-ranking loss defined in Equation~\eqref{si:eq:hierarchy-order}.

\subsubsection{Loss weighting and optimization}
\label{si:subsubsec:loss-weighting}

Raw losses are not directly comparable across targets with different domain
sizes or target entropies. Let \(b_q\) denote target \(q\)'s loss under a
trivial equal-score prediction over its admissible alternatives. An initial
family budget \(\lambda_{f(q)}\) is distributed among the targets belonging
to family \(f(q)\) in proportion to inverse null loss:
\begin{equation}
w^{(0)}_q
=
\lambda_{f(q)}
\frac{
b_q^{-1}
}{
\sum_{r:f(r)=f(q)}b_r^{-1}
}.
\label{si:eq:target-weight}
\end{equation}
This normalization guarantees that dividing a relational family into
multiple classification periods or diffusion depths does not mechanically
increase its initial total weight.

The initial family budgets in the selected specification are \(0.30\) for
labour mobility, \(0.25\) for input--output structure, \(0.125\) for common
ownership, \(0.10\) for the hierarchy, and \(0.10\) for the classification
concordances. These are starting loss weights rather than probabilities and
are subsequently adjusted by dynamic reweighting.

For target \(q\), let \(\mathcal{L}_{q,e}\) be its raw loss in epoch \(e\).
The implementation maintains an exponential moving average,
\begin{equation}
\overline{\mathcal{L}}_{q,e}
=
0.9\,
\overline{\mathcal{L}}_{q,e-1}
+
0.1\,
\mathcal{L}_{q,e},
\label{si:eq:loss-ema}
\end{equation}
initialized from the first-epoch loss. The dynamic reweighting ratio is
\begin{equation}
\rho_{q,e}
=
\min\left\{
\frac{
\overline{\mathcal{L}}_{q,1}
}{
\overline{\mathcal{L}}_{q,e}
},
20
\right\}.
\label{si:eq:dynamic-reweight}
\end{equation}
If this ratio would exceed \(2\), the loss must have improved by at least
\(10\%\) relative to its most recent stall reference. Otherwise, the ratio is
capped at \(2\) and the target is flagged as stalled.

The selected specification additionally applies a target-specific saturation
threshold equal to \(20\%\) of the null loss:
\begin{equation}
h_q=0.2b_q.
\label{si:eq:saturation-threshold}
\end{equation}
Below this threshold, the target contributes zero gradient in that epoch. Other targets and accumulated optimizer momentum can still move the shared embeddings. The joint loss in epoch \(e\) is therefore
\begin{equation}
\mathcal{L}_e
=
\sum_q
w^{(0)}_q
\rho_{q,e}
\left[
\mathcal{L}_{q,e}-h_q
\right]_+,
\label{si:eq:joint-loss}
\end{equation}
where \([x]_+=\max(x,0)\).

All target losses are computed from the same effective latent matrix in the
same forward pass. The embedding vectors and target-specific temperatures
are updated jointly with Adam for 500 full-batch epochs, using a learning
rate of \(10^{-2}\) and random seed 42. One joint backward pass and optimizer
step are performed per epoch. After training, the effective vectors are
normalized to unit length, and cosine similarity defines the common
shared latent geometry.

For a normalized categorical row, the derivative of raw KL or cross-entropy with respect to an off-diagonal score is $(Q^{(q)}_{ij}-P^{(q)}_{ij})/|\mathcal A_q|$, where $\mathcal A_q$ is the set of active rows. Connections assigned more target probability than predicted probability contribute pressure to increase their scores. The reverse contributes pressure to decrease scores. These contributions are combined across targets, scaled by effective weights, and passed through saturation. Shared embedding vectors couple the pairwise comparisons, so targets can exert competing gradients.

Let $H$ be the fixed matrix that averages four-digit descendants for each hub. Writing the effective embedding matrix as $U=HZ$, hub gradients reach the four-digit parameters through $H^{\mathsf T}(\partial\mathcal L/\partial U)$. Gradients also pass through cosine normalization and each target's learned log-temperature. The clamp in the temperature transformation has zero derivative outside its permitted interval. Dynamic weights are calculated from detached scalar losses and are treated as constants during each backward pass. The target matrices, domain masks, diffusion calculations, sentence encoder, PCA, and hub aggregation remain fixed. Training exports the final parameter state; no checkpoint is selected by loss.

\subsection{Evaluation of the shared latent representation}
\label{si:subsec:embedding-evaluation}

We evaluate the learned representation along three dimensions: reconstruction
of the constituent relational evidence, preservation of the official
classification structure, and alignment across successive classification
periods.

Reconstruction of labour-mobility and common-ownership relatedness is measured
by the Spearman correlation between observed pairwise relatedness and cosine
similarity in the learned representation, separately for SNI92, SNI02, and
SNI07. Input--output reconstruction is evaluated for SNI07 at the two-digit
division level in two ways. First, we correlate input--output relations with
cosine similarity between the corresponding effective two-digit aggregate
vectors. Second, we correlate input--output relations with the mean cosine
similarity across all pairs of four-digit industries belonging to the two
divisions.

Cross-version alignment is evaluated as a retrieval problem for the SNI92 to
SNI02 and SNI02 to SNI07 concordances. For every source code, all codes in
the subsequent classification are ranked by cosine similarity. Because a
source code can have multiple valid successors, we report mean reciprocal
rank, mean average precision over the complete set of valid successors, and
\(\mathrm{Hit@}k\) for
\[
k\in\{1,5,10,20\}.
\]
In this implementation, \(\mathrm{Hit@}k\) equals one for a source code
when at least one valid successor occurs among its first \(k\) retrieved
codes and zero otherwise.

Preservation of the official hierarchy is evaluated for SNI07 four-digit
industries. We compare cosine similarities between industries belonging to
the same three-digit group, the same two-digit division but different
three-digit groups, the same section but different two-digit divisions, and
different sections. Ordinal preservation is summarized by the Spearman
correlation between cosine distance and the resulting four-level
classification-tree distance (1 for the same three-digit group to 4 for different
sections). Because 82\% of the 188,805 SNI07 pairs lie in different sections, the
correlation is computed on pairs balanced across the four tiers: all 865
same-group pairs and all 3,594 same-division pairs, plus 5,000 same-section and
5,000 different-section pairs drawn at random with seed 42 (14,459 pairs).
Same-section pairs are drawn by selecting a section at random and then two of its
industries from different divisions; draws are independent, so a pair can recur.
The same design is applied to the text-encoder baseline. Mean similarities by tier
use all pairs. We also calculate the cosine-distance
silhouette score of SNI07 sections.

All quantitative results use the original cosine geometry. The cosine-distance silhouette for SNI07 sections is $-0.0461$, indicating that these sections do not form globally separated clusters in the learned representation. A two-dimensional projection is not used to calculate opportunity density.

For comparison, the same evaluation metrics are computed using the original
384-dimensional, normalized
description embeddings from \texttt{sentence-\allowbreak transformers/\allowbreak all-\allowbreak MiniLM-\allowbreak L6-\allowbreak v2}. This
text-only baseline uses the same encoder and industry descriptions that
provide the initialization of the learned representation. It is not subjected
to the subsequent 64-dimensional principal-components projection. Differences
between the baseline and learned representation therefore reflect both the
dimensionality reduction and the subsequent relational optimization.

Labour mobility, common ownership, input--output structure, the hierarchy,
and classification concordances all contribute to model fitting. Their
reconstruction, hierarchy, and retrieval statistics should therefore be
interpreted as transductive fidelity diagnostics rather than as independent
or out-of-sample validation. Regional outcomes provide a downstream assessment of empirical relevance. They are excluded from the training objective, but some training inputs derive from overlapping register data. Section~\ref{si:subsubsec:holdout} therefore re-estimates the regional models with representations trained without the evaluated municipalities or years.

\subsubsection{Regional employment panel}
\label{si:subsubsec:regional_employment_panel}

The regional employment panel is constructed from individual-level employment
records for 1990--2019. Each individual is assigned to the municipality and
four-digit industry of their workplace. We aggregate these observations to
obtain employment
\[
E_{mjt},
\]
where \(E_{mjt}\) denotes the number of workers employed in industry \(j\), in
municipality \(m\), in year \(t\).

Municipal identifiers are harmonized over time using a municipality
crosswalk. Industry codes are evaluated within three classification periods:
SNI92 for explanatory years 1990--2000, SNI02 for 2002--2005, and SNI07 for
2007--2018. Outcomes are measured in year \(t+1\), so the corresponding outcome
years extend through 2001, 2006, and 2019, respectively. Observations with
missing or invalid municipality or industry identifiers are excluded.

\subsubsection{Construction of entry and exit variables}
\label{si:subsubsec:regional_entry_exit}

Entry and exit are defined on classification-specific
municipality--industry panels from the presence or absence of employment.
The risk set for industry entry contains industries that are absent from a
municipality in year \(t\):
\[
\mathcal{R}^{\mathrm{entry}}_t
 =
 \{(m,j):E_{mjt}=0\}.
\]
The entry outcome is
\[
Y^{\mathrm{entry}}_{mjt+1}
 =
 \mathbf{1}\{E_{mjt+1}>0\},
 \qquad
 (m,j)\in\mathcal{R}^{\mathrm{entry}}_t.
\]
Thus, an entry occurs when an industry that was absent in year \(t\) has
positive employment in year \(t+1\).

The exit risk set contains industries that are present in year \(t\):
\[
\mathcal{R}^{\mathrm{exit}}_t
 =
 \{(m,j):E_{mjt}>0\}.
\]
The exit outcome is
\[
Y^{\mathrm{exit}}_{mjt+1}
 =
 \mathbf{1}\{E_{mjt+1}=0\},
 \qquad
 (m,j)\in\mathcal{R}^{\mathrm{exit}}_t.
\]
These definitions adapt the broader regional-diversification approach of
studying changes in local activity presence
\cite{hidalgoProductSpaceConditions2007,boschmaRelatednessDriverRegional2017}.

\subsubsection{Identification of startups}
\label{si:subsubsec:regional_startups}

Startup formation is identified by combining the individual employment records
with establishment-demography information. Employment records are first
aggregated by organization number and year. A candidate startup must satisfy
the following conditions: the organization number is not observed in the
immediately preceding year; the organization operates a single establishment;
and its initial employment is no greater than ten workers.

Candidate organizations are then matched to the establishment-demography
records using organization number, establishment number, and year. We retain
demographic event codes \(1\), \(2\), \(3\), \(6\), \(7\), and \(8\), while
excluding events classified as mergers or continuations of existing
organizations. The currently implemented specification does not impose an
additional employment-growth filter.

Organizations meeting these criteria are aggregated to the
municipality--industry--founding-year level. Let \(S_{mjt}=1\) indicate that
at least one such organization is founded in municipality \(m\) and
industry \(j\) in year \(t\). Startup formation is evaluated among industries
that are absent from the municipality in the preceding year:
\[
Y^{\mathrm{startup}}_{mjt+1}
 =
 S_{mjt+1},
 \qquad
 (m,j)\in\mathcal{R}^{\mathrm{entry}}_t.
\]
The variable therefore measures the entry of a new industry through startup
formation, rather than subsequent startup growth. The construction is
oriented toward established approaches to identifying new firms and their role
in regional diversification
\cite{anderssonCharacteristicsPerformanceNew2013,
grillitschDoesTimingIntegrating2021}.

\subsubsection{Opportunity density}
\label{si:subsubsec:regional_opportunity_density}

Let \(\mathbf{z}_j\) denote the learned unit-normalized embedding of industry
\(j\) in the shared latent representation. Latent proximity between industries \(i\) and \(j\) is measured by cosine similarity:
\[
c_{ij}
 =
 \mathbf{z}_i^{\mathsf T}\mathbf{z}_j.
\]
Opportunity density measures how aligned a candidate industry is on average to all other industries already present in the municipality. The focal
industry is excluded from its own density calculation.

In the main specification, density is the log-employment-weighted arithmetic
mean of the similarity between industries:
\[
D^{\mathrm{A,log}}_{mjt}
 =
 \frac{
   \sum_{i\neq j}W^{\log}_{mit}c_{ij}
 }{
   \sum_{i\neq j}W^{\log}_{mit}
 },
 \qquad
 W^{\log}_{mit}=\log(1+E_{mit}).
\]
Log-transforming employment before weighting dampens the influence of the
largest regional industries relative to a raw employment weight, so that
the measure gives less weight to a few very large industries.

We examine three alternative constructions as robustness checks: the
employment-weighted arithmetic mean using raw (untransformed) employment,
\[
D^{\mathrm{A}}_{mjt}
 =
 \frac{
   \sum_{i\neq j}E_{mit}c_{ij}
 }{
   \sum_{i\neq j}E_{mit}
 },
\]
and the corresponding weighted geometric means. Because cosine similarity can
be negative, similarities are first mapped to the unit interval:
\[
s_{ij}
 =
 \max\left\{
 \frac{c_{ij}+1}{2},\epsilon
 \right\},
\]
where \(\epsilon=10^{-12}\). Geometric density under weight \(W_{mit}\)
(raw \(E_{mit}\) or log-transformed \(W^{\log}_{mit}\)) is then
\[
D^{\mathrm{G}}_{mjt}
 =
 \exp\left[
 \frac{
   \sum_{i\neq j}W_{mit}\log(s_{ij})
 }{
   \sum_{i\neq j}W_{mit}
 }
 \right].
\]
Combining the arithmetic or geometric aggregation rule with raw or
log-transformed employment produces four density specifications. The
log-employment-weighted arithmetic mean, \(D^{\mathrm{A,log}}\), is the main
specification used throughout; the raw-employment arithmetic mean, the
raw-employment geometric mean, and the log-employment geometric mean are
robustness specifications. Across the entry, exit, and startup formation
outcomes, all four specifications yield coefficients of the same sign and
statistically significant at the 1\% level (Table~\ref{si:tab:density_robustness}). Log-weighting changes coefficient magnitudes without changing their signs; it does not increase every coefficient under every aggregation rule.

Before estimation of the main models, density is scaled by its standard deviation over the pooled
regional evaluation panel of each outcome, across all three classification periods:
\[
D^{*}_{mjt}
 =
 \frac{D_{mjt}}{\operatorname{SD}(D)}.
\]
When the main arithmetic measure has zero total weight on other industries, the implementation returns zero. This is a computational convention, not evidence that opportunity is absent. For the geometric variants, the same empty-weight case returns one.

The variable is not mean-centered. A one-unit increase in \(D^{*}_{mjt}\)
therefore corresponds to a one-standard-deviation increase in opportunity
density. The multiple regressions in Section~\ref{si:subsubsec:multiple-regression} instead divide each density by its own within-period standard deviation.

\subsubsection{Regression design}
\label{si:subsubsec:regional_regression}

For each outcome $k$ (industry entry, industry exit, or startup formation) and classification period, we estimate linear probability models
\begin{equation}
Y^{k}_{mj,t+1}=\beta^{k}D^{*}_{mjt}+\alpha_{mt}+\gamma_j+\varepsilon^{k}_{mj,t+1},
\label{si:eq:si-regional-main}
\end{equation}
with municipality$\times$year fixed effects $\alpha_{mt}$ and industry fixed effects $\gamma_j$. Municipality$\times$year effects absorb everything that varies at the level of a municipality in a given year, such as total employment, the number of active industries, and local business cycles. The coefficient $\beta^k$ is identified from differences in density across industries within the same municipality and year, after accounting for persistent industry differences. Each classification period is estimated separately because code strings overlap across versions but denote different industries.

The risk sets are unbalanced: entry and startup formation are defined for industries absent from a municipality in year $t$, and exit for industries present. Singleton observations, which are alone in a fixed-effect group, are removed iteratively. Outcome and density are then residualized on both sets of fixed effects by alternating projections. Iteration stops when the largest absolute group-mean correction, scaled by the original standard deviation of its variable (with a floor of $10^{-12}$), is below $10^{-10}$. The coefficient is the least-squares coefficient of the residualized outcome on residualized density.

Opportunity density depends on each industry's position in the latent space, motivating allowance for residual dependence across municipalities for the same industry as well as within municipalities. Standard errors are clustered by municipality and industry~\cite{cameronRobustInferenceMultiway2011}, using
\[
V=V_{\mathrm{municipality}}+V_{\mathrm{industry}}-V_{\mathrm{municipality}\cap\mathrm{industry}},
\]
with a $G/(G-1)$ small-sample factor for each component, where $G$ is the number of clusters in that component. The implementation symmetrizes the covariance estimate and clips negative eigenvalues to zero. Confidence intervals and $p$-values use a $t$ distribution with $\min(G_{\mathrm{municipality}},G_{\mathrm{industry}})-1$ degrees of freedom (288 or 289 in these analyses); $p$-values below 0.001 are reported as $p<0.001$.

Year-specific coefficients are estimated in the same model by replacing $D^{*}_{mjt}$ with its interactions with base-year indicators. They use the same fixed effects and clustering as the period estimate. Table~\ref{si:tab:regional-samples} gives sample sizes after singleton removal, baseline outcome rates, and period estimates.

Because the dependent variable is binary, $\beta^k$ is reported as an association with the probability of the outcome, in percentage points ($100\beta^k$). To express its magnitude relative to the rarity of the outcome, we divide it by the observed baseline rate within the corresponding risk set and period:
\[
\overline{Y}^{k}_{r}=\frac{1}{N_r}\sum_{(m,j,t)\in r}Y^{k}_{mj,t+1},
\qquad
100\times\frac{\beta^{k}_{r}}{\overline{Y}^{k}_{r}}.
\]
For example, a coefficient of $0.03$ and a baseline rate of $0.05$ correspond to a three-percentage-point association, or $60\%$ of the observed baseline rate. The coefficient-to-baseline ratio is a scale comparison, not a relative risk or a causal percentage change; a ratio below $-100\%$ does not imply a negative event probability.

\subsubsection{Spatial and temporal hold-out and training stability}
\label{si:subsubsec:holdout}

The relational sources and the regional outcomes partly derive from the same register data. To assess whether the associations depend on this overlap, we retrain the representation without the municipalities or years in which density is evaluated. All other training settings remain unchanged, and the candidate panels, outcomes, and density formula are those of the main models. Only the representation from which cosine similarities are taken changes.

\textit{Spatial hold-out.} The 290 municipalities are grouped into quintiles of mean annual workplace employment (1990--2019) and assigned at random within each quintile to five folds of 58 municipalities; Stockholm, Gothenburg, and Malmö are placed in different folds. For each fold, labour mobility and common ownership are rebuilt after removing every person-year whose workplace lies in the fold, and the representation is retrained. Input--output relations are national and remain unchanged. Workplace codes that cannot be assigned to a municipality (0.25\% of employed person-years) are retained in every fold. The density of each municipality is then calculated from its own employment and the representation that excluded it. Each of the five representations implies its own density level for every industry. With a common industry fixed effect, these level differences would remain in the regressor as noise unrelated to the outcomes and bias the coefficient towards zero. The pooled models therefore include municipality$\times$year and industry$\times$fold fixed effects. Because each municipality belongs to one fold, all fixed effects are then fold-specific, and the coefficient is a precision-weighted combination of the coefficients within the five folds. Applied to the reported representation, this specification changes the coefficients by at most $0.15$ percentage points (Table~\ref{si:tab:holdout-spatial}). The procedure is repeated for three random fold assignments.

\textit{Temporal hold-out.} For $T_0=2015$, $2016$, $2017$, and $2018$, the representation is retrained on labour mobility restricted to moves up to $T_0-1\rightarrow T_0$, common ownership up to $T_0$, and input--output tables with source years up to $T_0$. In the hold-out test, density in explanatory year $T_0+1$ is related to outcomes in $T_0+2$ ($T_0=2015$--$2017$), so neither the employment underlying the density nor the outcomes entered training. The three explanatory years 2016--2018 of the SNI07 period are estimated jointly with year-specific coefficients and industry$\times$year fixed effects, for the reason given above. In a second test, density in $T_0$ is related to entry and exit $h=1$, $2$, or $3$ years later, with the definitions of the main models applied between $T_0$ and $T_0+h$ (startup formation: $h=1$ only). Windows are pooled with industry$\times T_0$ fixed effects. In both tests, the reported representation is estimated with the same specification on the same observations.

\textit{Training stability.} Full-batch training from the text initialization involves almost no randomness, so changing the random seed alone hardly changes the result. We therefore perturb the initialization: Gaussian noise with variance $0.5^2/64$ per dimension is added to each normalized initial vector before renormalization, giving a mean cosine similarity of $0.90$ with the unperturbed initialization. Ten representations are trained from independent perturbations. Training is deterministic on a given machine but not bitwise reproducible across machines; we therefore also retrain the reported representation without perturbation.

\textit{Results.} In the spatial hold-out, the coefficients are $76$--$90\%$ of the main estimates for industry entry, $101$--$102\%$ for industry exit, and $82$--$92\%$ for startup formation, all with $p<0.01$ and with the same conclusions for all three fold assignments (Table~\ref{si:tab:holdout-spatial}). Estimated separately for the 58 municipalities of each fold, 42 of 45 entry coefficients, 43 of 45 startup-formation coefficients, and all exit coefficients have the sign of the main estimates. In the temporal hold-out, the coefficients are $77\%$, $97\%$, and $75\%$ of the main estimates on the same observations (Table~\ref{si:tab:holdout-temporal}). The year-specific confidence intervals exclude zero except for startup formation in 2017 ($0.75$ percentage points, 95\% CI $-0.12$ to $1.62$). Over longer horizons, the hold-out coefficients grow with $h$, as do those of the main representation, and remain at $75$--$98\%$ of them. Across perturbed initializations, the standard deviation of the coefficients is at most $0.17$ percentage points and less than a fifth of their standard errors (Table~\ref{si:tab:holdout-seeds}). The evaluation metrics of the representation vary as little: across the ten runs, the labour-mobility and common-ownership correlations for SNI07 are $0.565\pm0.003$ and $0.694\pm0.003$ (mean $\pm$ SD; reported representation $0.562$ and $0.694$), the input--output correlation is $0.910\pm0.0004$, the hierarchy correlation $0.374\pm0.002$, and SNI02-to-SNI07 Hit@1 $0.715\pm0.012$. The ten nearest neighbours of an SNI07 industry overlap with a mean Jaccard index of $0.85$ between runs, and pairwise cosine similarities correlate at $0.98$.

\subsubsection{Multiple regressions with relational-source densities}
\label{si:subsubsec:multiple-regression}

To assess whether opportunity density carries information beyond the individual relational sources, we construct a density for each view with the same formula as $D^{\mathrm{A,log}}$ (log-employment weights, focal industry excluded), replacing the cosine similarity $c_{ij}$ with the view's relation between industries $i$ and $j$:
\begin{itemize}
\item Labour mobility and common ownership: the row-normalized transition matrices $P^{(\ell)}_{ij}$ of Eq.~\eqref{si:eq:row-normalization} used in training, so that the density of $j$ sums the shares of local industries' relatedness directed towards $j$.
\item Input--output relations: $\phi^{\mathrm{io}}$ for the industries' two-digit divisions for pairs in different divisions, with zero within a division; no SNI92 source is available.
\item Industry hierarchy: 3 for the same three-digit group, 2 for the same division but different groups, 1 for the same section but different divisions, and 0 otherwise.
\item Text initialization: cosine similarity of the untrained 64-dimensional PCA initialization (Section~\ref{si:subsec:text-initialization}).
\end{itemize}
All densities are computed on the same candidate panels as the main analysis. For each outcome, classification period, and view $V$, we estimate
\begin{equation}
Y^{k}_{mj,t+1}=\beta^{k}_{O}D^{O*}_{mjt}+\beta^{k}_{V}D^{V*}_{mjt}+\alpha_{mt}+\gamma_j+\varepsilon^{k}_{mj,t+1},
\label{si:eq:si-regional-multiple}
\end{equation}
where $D^{O*}$ is opportunity density and $D^{V*}$ the view's density, each divided by its standard deviation within the period, with the fixed effects, estimation, and clustering of Section~\ref{si:subsubsec:regional_regression}. The coefficient $\beta^{k}_{O}$ measures the association of opportunity density holding the view's density constant, and vice versa. Each density uses its own standard deviation, so differences in coefficient size between densities describe their respective scales. This within-period scaling also differs from the pooled scaling of the main models; changes in coefficient magnitude across these analyses cannot be attributed solely to including the second density.

The models are estimated for industry entry, industry exit, and startup formation (main text, Fig.~\ref{fig:multiple-regression}; Table~\ref{si:tab:multiple_regression}) and for positive employment and wage growth (Section~\ref{si:subsec:growth}; Fig.~\ref{si:fig:multiple-regression-growth}; Table~\ref{si:tab:multiple_regression_growth}). The main-text statement that opportunity density remains associated in 41 of 42 models refers to its 95\% confidence interval excluding zero in the models in Table~\ref{si:tab:multiple_regression}. The exception is industry entry in SNI07 with labour-mobility density ($1.66$ percentage points; 95\% CI $-0.29$ to $3.61$). These intervals are pointwise and are not adjusted for multiple comparisons.

\subsubsection{Fixed-effects specification and inference}
\label{si:subsubsec:fe-robustness}

Table~\ref{si:tab:fe_robustness} compares the main specification with additive municipality, year, and industry fixed effects and with municipality$\times$industry and year fixed effects. All three specifications use the estimation and two-way clustering described in Section~\ref{si:subsubsec:regional_regression}. These robustness models include opportunity density as the sole density regressor. Figure~\ref{si:fig:fe_robustness_annual} shows year-specific coefficients for the main and additive specifications, together with period estimates for the municipality$\times$industry specification.

The additive specification gives estimates close to the main specification in SNI02 and SNI07. In SNI92, industry-entry and startup-formation coefficients are smaller ($4.50$ versus $6.04$ and $0.87$ versus $1.05$ percentage points), with overlapping confidence intervals. Their signs and the conclusion of positive associations are retained. Overlapping intervals do not by themselves establish equivalence between specifications.

Municipality$\times$industry fixed effects identify the coefficient from changes in density over time within a municipality--industry cell, net of common year effects. The eligible observations can change when an industry enters or exits, and singleton removal also changes the estimation sample. In SNI92 and SNI07 the coefficients retain their signs and their confidence intervals exclude zero. For SNI07, the entry and startup-formation coefficients are larger than in the main specification ($6.44$ and $3.33$ percentage points) and the exit coefficient is smaller in magnitude ($-8.94$). For SNI92 all three magnitudes are smaller (entry $2.51$, exit $-3.74$, startup formation $0.52$). In SNI02, which covers four base years, all three intervals include zero. These estimates therefore qualify the precision of associations identified from within-cell changes in that period. Figure~\ref{si:fig:fe_robustness_annual} reports period estimates for this specification rather than year-specific coefficients.

\subsection{Employment and wage growth}
\label{si:subsec:growth}

Employment growth is $\operatorname{asinh}(E_{mj,t+1})-\operatorname{asinh}(E_{mjt})$, evaluated for industries with positive employment in at least one of $t$ and $t+1$. Wage growth is the change in the inverse hyperbolic sine of mean annual labour income, evaluated for cells with more than five workers in both years. The outcomes equal one when the respective growth measure is positive. The employment-growth sample therefore also includes cells where employment appears or disappears; it is not restricted to industries present in both years. We relate these outcomes to the main opportunity density $D^{\mathrm{A,log}}$ using the regression design of Section~\ref{si:subsubsec:regional_regression} (Figs.~\ref{si:fig:si-growth-density} and \ref{si:fig:si-wage-growth}) and the multiple regressions of Section~\ref{si:subsubsec:multiple-regression} (Fig.~\ref{si:fig:multiple-regression-growth}; Table~\ref{si:tab:multiple_regression_growth}).

Opportunity density is associated with a higher probability of positive employment growth: $5.22$ percentage points in SNI92 (95\% CI $3.50$--$6.95$), $3.53$ in SNI02 ($1.57$--$5.48$), and $8.21$ in SNI07 ($6.42$--$9.99$; all $p<0.001$). These coefficients correspond to $8$--$21\%$ of baseline rates. Positive wage-growth associations are $3.99$ percentage points in SNI92 (95\% CI $1.88$--$6.10$; $p<0.001$), $2.82$ in SNI02 ($0.74$--$4.89$; $p=0.008$), and $2.54$ in SNI07 ($0.39$--$4.70$; $p=0.021$), or $4$--$6\%$ of baseline rates.

None of the opportunity-density coefficients retains a positive association with a 95\% confidence interval excluding zero once labour-mobility density is included. The opportunity-density coefficients for employment growth ($-0.20$, $-0.04$, $1.59$) and for wage growth in SNI92 and SNI02 ($0.18$, $0.12$) have intervals including zero. The wage-growth coefficient in SNI07 is negative ($-2.15$; 95\% CI $-4.19$ to $-0.11$), whereas labour-mobility density remains positive with intervals excluding zero throughout (Fig.~\ref{si:fig:multiple-regression-growth}; Table~\ref{si:tab:multiple_regression_growth}). Labour mobility thus retains an association with these growth outcomes after opportunity density is accounted for. The main text focuses on industry entry, industry exit, and startup formation.

\subsection{Evaluation KL and the text baselines}
The source-wise evaluation KL values in Table~\ref{si:tab:source-period-metrics} use a fixed cosine-softmax temperature of $\tau=0.05$. They are separate diagnostics, not the target-specific optimized training losses. Training learns a distinct temperature for each target within $[\exp(-1),\exp(1)]$. The reconstruction and retrieval baseline is the original 384-dimensional sentence encoder. In the multiple regressions of Section~\ref{si:subsubsec:multiple-regression}, the text initialization is the untrained 64-dimensional PCA semantic initialization. No language-model parameters are fine-tuned.

\clearpage

\end{document}